\documentclass[10pt,twocolumn,letterpaper]{article}

\usepackage[pagenumbers]{cvpr} %

\usepackage[most]{tcolorbox}

\usepackage[normalem]{ulem}
\usepackage{placeins}
\usepackage{algorithm}
\usepackage{algorithmic}
\usepackage{multirow}
\usepackage{tikz}
\usetikzlibrary{positioning,calc,arrows.meta,backgrounds}
\newcommand{\cmark}{\ensuremath{\checkmark}}
\newcommand{\xmark}{\ensuremath{\times}}
\newcommand{\pmark}{\ensuremath{\circ}}

\usepackage{array}

\definecolor{cvprblue}{rgb}{0.21,0.49,0.74}
\usepackage[pagebackref,breaklinks,colorlinks,allcolors=cvprblue]{hyperref}

\newcommand{\method}{{\sc vFedBench}}

\def\confName{CVPR}
\def\confYear{2027}

\title{\method{}: An Auditable Manipulation-Resistant Leaderboard for Image-to-Video Models}

\author{%
  \begin{minipage}[t]{\dimexpr\textwidth-2\tabcolsep\relax}
    \vspace{-26pt}%
    \centering
    \fontencoding{T1}\fontsize{10}{11.6}\selectfont
    \newcommand{\vfbref}[1]{\raisebox{.38em}{\fontsize{6.5}{7}\selectfont\bfseries\color{cvprblue}##1}}%
    Shashank Agnihotri\vfbref{1}\hspace{15pt}%
    João Alves Ribeiro\vfbref{2}\hspace{15pt}%
    Christian Nielsen-Garcia\vfbref{3}\hspace{15pt}%
    Ada Görgün\vfbref{4}\hspace{15pt}%
    Tong Liu\vfbref{5,22,24}\\
    Mahmoud Al-Zaitoun\vfbref{6}\hspace{10pt}%
    Jiahao Wang\vfbref{7}\hspace{10pt}%
    Zaiqian Chen\vfbref{8}\hspace{10pt}%
    Ruchika Gupta\vfbref{9}\hspace{10pt}%
    Gerard de Melo\vfbref{10}\hspace{10pt}%
    Marco Cipriano\vfbref{10}\\
    Jonas Fischer\vfbref{4}\hspace{16pt}%
    Umut Kaan Kavaklı\vfbref{4}\hspace{16pt}%
    Luchao Qi\vfbref{11}\hspace{16pt}%
    Amr Ramadan Aly\vfbref{12}\hspace{16pt}%
    Matthaeus Wolff\vfbref{13}\\
    Mohammadreza Salehi\vfbref{14}\hspace{7.2pt}%
    Kai Wittenmayer\vfbref{4}\hspace{7.2pt}%
    Gengyuan Zhang\vfbref{5,22}\hspace{7.2pt}%
    Mohamed Ashfaq Anwerdeen\vfbref{15}\hspace{7.2pt}%
    Dhimitrios Duka\vfbref{4}\\
    Yimu Wang\vfbref{16}\hspace{11pt}%
    Yilun Liu\vfbref{5,22}\hspace{11pt}%
    Emad Bahrami\vfbref{17,23}\hspace{11pt}%
    Rita Torres Sousa\vfbref{1}\hspace{11pt}%
    Andreea Iana\vfbref{1}\hspace{11pt}%
    Lorena Stracke\vfbref{18}\\
    Steffen Jung\vfbref{1}\hspace{12pt}%
    Zerui Cheng\vfbref{19}\hspace{12pt}%
    Janis Keuper\vfbref{20,1}\hspace{12pt}%
    Micah Goldblum\vfbref{8}\hspace{12pt}%
    Margret Keuper\vfbref{1,4}\hspace{12pt}%
    Ruben Wolff\vfbref{21}\endgraf
    \vspace{4pt}
    \fontsize{8.45}{9.6}\selectfont
    \vfbref{1}\,University of Mannheim\hspace{17pt}%
    \vfbref{2}\,Massachusetts Institute of Technology\hspace{17pt}%
    \vfbref{3}\,University of California, Los Angeles\\
    \vfbref{4}\,Max Planck Institute for Informatics, Saarland Informatics Campus\hspace{12pt}%
    \vfbref{5}\,LMU Munich\hspace{12pt}%
    \vfbref{6}\,University Medical Center Göttingen\\
    \vfbref{7}\,Johns Hopkins University\hspace{10pt}%
    \vfbref{8}\,Columbia University\hspace{10pt}%
    \vfbref{9}\,Michigan State University\hspace{10pt}%
    \vfbref{10}\,Hasso Plattner Institute, University of Potsdam\\
    \vfbref{11}\,University of North Carolina at Chapel Hill\hspace{16pt}%
    \vfbref{12}\,Alexandria University\hspace{16pt}%
    \vfbref{13}\,Microsoft\hspace{16pt}%
    \vfbref{14}\,University of Amsterdam\\
    \vfbref{15}\,Otto von Guericke University Magdeburg\hspace{13pt}%
    \vfbref{16}\,University of Waterloo\hspace{13pt}%
    \vfbref{17}\,University of Bonn\hspace{13pt}%
    \vfbref{18}\,University of Siegen\\
    \vfbref{19}\,Princeton University\hspace{15pt}%
    \vfbref{20}\,Offenburg University\hspace{15pt}%
    \vfbref{21}\,Forest AI\hspace{15pt}%
    \vfbref{22}\,Munich Center for Machine Learning (MCML)\\
    \vfbref{23}\,Lamarr Institute for Machine Learning and Artificial Intelligence\hspace{15pt}%
    \vfbref{24}\,Konrad Zuse School of Excellence in Reliable AI (relAI)\endgraf
    \vspace{-15pt}%
  \end{minipage}%
}

\begin{document}
\maketitle
\begin{abstract}
Image-to-video generation is now a commercial product category, yet the leaderboards that rank these models remain easy to game and hard to interpret: public prompt suites leak into training data, and centralized human arenas can be cherry-picked or quietly steered.
We introduce \method{}, a federated, auditable image-to-video benchmark, in which independent institutions generate private test items from a shared seeded prompt template, collect blind pairwise votes alongside an eight-item failure checklist covering prompt following, consistency, stability, and physical plausibility, and commit to every scored item before public randomness selects a subset for audit.
From 4,457 pairwise votes and 9,010 checklist ratings, we find that a single preference ranking hides what matters when choosing a model.
The ranking tracks the average failure rate, but not general failures: all models fail a majority of rigid-body collisions (57\%–94\%), and collisions, clipping, and impossible body motion do not correlate with rank.
The leader, \texttt{minimax h3-max}, fails to preserve the subject's appearance in 28\% of clips, more than five times as often as \texttt{gemini omni flash} (5\%), so a user in need of stable identities ought to choose a different model.
Raters often disagree on individual checks, yet the ranking remains stable across random rater splits and across institutions.
\method{} thus turns a leaderboard into one that can be audited and that shows where human observers believe each model failed.

\end{abstract}

\section{Introduction}
\label{sec:intro}
\begin{figure}[t]
    \centering
    \resizebox{\linewidth}{!}{\definecolor{acc}{HTML}{2F5DA8}  %
\definecolor{mdl}{HTML}{C8742B}  %
\definecolor{ink}{HTML}{333333}
\tikzset{
  person/.pic={\fill (0,0.075) circle (0.045); \fill (-0.075,-0.06) arc (180:0:0.075 and 0.07) -- cycle;},
  doc/.pic={\draw[line width=0.45pt] (-0.06,-0.08) -- (-0.06,0.08) -- (0.03,0.08) -- (0.06,0.05) -- (0.06,-0.08) -- cycle;
            \foreach \y in {0.03,-0.01,-0.05} \draw[line width=0.35pt] (-0.035,\y) -- (0.035,\y);},
  film/.pic={\draw[line width=0.45pt,rounded corners=0.3pt] (-0.085,-0.06) rectangle (0.085,0.06);
             \fill (-0.02,-0.03) -- (-0.02,0.03) -- (0.035,0) -- cycle;},
  lock/.pic={\draw[line width=0.5pt] (-0.04,0.0) -- (-0.04,0.04) arc (180:0:0.04) -- (0.04,0.0);
             \fill[rounded corners=0.3pt] (-0.065,-0.075) rectangle (0.065,0.01);},
  check/.pic={\draw[line width=0.45pt,rounded corners=0.3pt] (-0.065,-0.065) rectangle (0.065,0.065);
              \draw[line width=0.6pt] (-0.035,0.0) -- (-0.01,-0.03) -- (0.04,0.035);},
  dice/.pic={\draw[line width=0.45pt,rounded corners=0.8pt] (-0.065,-0.065) rectangle (0.065,0.065);
             \foreach \p in {(-0.03,0.03),(0,0),(0.03,-0.03)} \fill \p circle (0.011);},
  bars/.pic={\foreach \x/\h in {-0.05/0.07,0/0.12,0.05/0.04} \fill (\x-0.017,-0.06) rectangle (\x+0.017,-0.06+\h);},
}
\providecommand{\ovlab}[2]{\makebox[#1][l]{\hspace{0.3cm}#2}}
\begin{tikzpicture}[
  font=\fontfamily{phv}\selectfont\scriptsize, text=ink, >={Latex[length=3.2pt,width=2.6pt]},
  b/.style={draw=black!40, fill=white, rounded corners=1.5pt, line width=0.5pt,
            minimum height=0.56cm, inner xsep=3pt, align=center},
  a/.style={b, draw=acc!85, fill=acc!5},
  m/.style={b, draw=mdl!85, fill=mdl!5},
  ar/.style={->, line width=0.5pt, draw=black!55},
  da/.style={->, line width=0.5pt, draw=#1, dash pattern=on 2pt off 1.3pt},
  lbl/.style={font=\fontfamily{phv}\selectfont\tiny, text=black!75},
  hdr/.style={font=\fontfamily{phv}\selectfont\bfseries\scriptsize, text=black!65},
]
\node[b] (tmpl) at (1.95,0) {\ovlab{3.7cm}{Seeded prompt template}};
\pic[ink] at ($(tmpl.west)+(0.2,0)$) {doc};
\node[m] (api) at (6.25,0) {\ovlab{3.7cm}{Model APIs, pinned set $\mathcal{M}$}};
\pic[mdl] at ($(api.west)+(0.2,0)$) {film};
\node[b, anchor=north west] (s1) at (0.3,-0.98) {\ovlab{4.7cm}{Contributor: prompt + face image}};
\node[m, below=0.22cm of s1] (s2) {\ovlab{4.7cm}{Two pinned models render the clips}};
\node[b, below=0.22cm of s2] (s3) {\ovlab{4.7cm}{Raters: blind A/B vote + failure checklist}};
\node[a, below=0.22cm of s3] (s4) {\ovlab{4.7cm}{Node signs and commits item hashes}};
\pic[ink] at ($(s1.west)+(0.2,0)$) {person};
\pic[mdl] at ($(s2.west)+(0.2,0)$) {film};
\pic[ink] at ($(s3.west)+(0.2,0)$) {check};
\pic[acc] at ($(s4.west)+(0.2,0.01)$) {lock};
\draw[ar] (s1)--(s2); \draw[ar] (s2)--(s3); \draw[ar] (s3)--(s4);
\path (s4.south); \pgfgetlastxy{\xb}{\yb}\pgfmathsetmacro{\yb}{\yb/28.4527559-0.16}
\begin{pgfonlayer}{background}\draw[black!30, fill=black!4, line width=0.5pt, rounded corners=3pt] (0,-0.55) rectangle (5.5,\yb);\end{pgfonlayer}
\node[hdr, anchor=north west] at (0.1,-0.58) {Node 1};
\node[lbl, anchor=north east] at (5.4,-0.62) {private items, raters, storage};
\path (s2.south); \pgfgetlastxy{\xs}{\ys}\pgfmathsetmacro{\ys}{\ys/28.4527559}
\foreach \d in {0.12,0.06,0} {\begin{pgfonlayer}{background}
  \draw[black!30, fill=black!4, line width=0.5pt, rounded corners=3pt] ({5.85+\d},{-0.55-\d}) rectangle ({8.08+\d},{\ys-\d});\end{pgfonlayer}}
\node[hdr] at (6.97,-1.05) {Node 2 \,\dots\, $K$};
\node[lbl, align=center] at (6.97,{(\ys-1.25)/2}) {same template and steps,\\ own items and raters};
\draw[da=black!50] (1.15,|-tmpl.south) -- (1.15,|-s1.north);
\draw[da=mdl!80] (5.68,|-api.south) |- (s2.east);
\draw[da=mdl!80] (7.6,|-api.south) -- (7.6,-0.55);
\pgfmathsetmacro{\yr}{\yb-0.42}
\node[b, minimum width=4.3cm, anchor=north west] (relay) at (0.3,\yr) {AT Protocol relay\\[-1pt]{\tiny\color{black!60}public, signed records}};
\node[a, anchor=east, minimum height=0.56cm] (beacon) at (8.08,|-s4) {\ovlab{2.0cm}{drand beacon}};
\pic[acc] at ($(beacon.west)+(0.2,0)$) {dice};
\draw[ar] (s4.south|-0,\yb) -- (s4.south|-relay.north);
\draw[ar] (8.14,{\ys-0.12}) |- (relay.east);
\draw[da=acc] (beacon.west) -- (s4.east);
\node[lbl, text=acc, anchor=north] at (beacon.south) {selects 10\% to reveal};
\path (relay.south); \pgfgetlastxy{\xr}{\yy}\pgfmathsetmacro{\yi}{\yy/28.4527559-0.3}
\node[b, minimum width=2.15cm, anchor=north west] (v) at (0.12,\yi-0.36) {Verify commits};
\node[b, minimum width=2.3cm, right=0.2cm of v] (bt) {Bradley--Terry + CI};
\node[a, right=0.2cm of bt] (lb) {\ovlab{2.8cm}{Leaderboard, per node}};
\pic[acc] at ($(lb.west)+(0.2,0)$) {bars};
\draw[ar] (v)--(bt); \draw[ar] (bt)--(lb);
\path (v.south); \pgfgetlastxy{\xv}{\yv}\pgfmathsetmacro{\yv}{\yv/28.4527559-0.14}
\begin{pgfonlayer}{background}\fill[black!4, rounded corners=3pt] (0,\yi) rectangle (8.2,\yv);\end{pgfonlayer}
\node[hdr, anchor=north west] at (0.1,\yi-0.02) {Public indexer};
\draw[ar] (relay.south) -- (relay.south|-0,\yi);
\end{tikzpicture}}
    \caption{Overview of \method{}. Each institution runs a node with its own private test items and raters, all generated from one shared seeded template. Nodes commit to every rated item, a public beacon selects 10\% for audit, and an indexer verifies the commitments and builds the leaderboard.}
    \label{fig:method}
\end{figure}
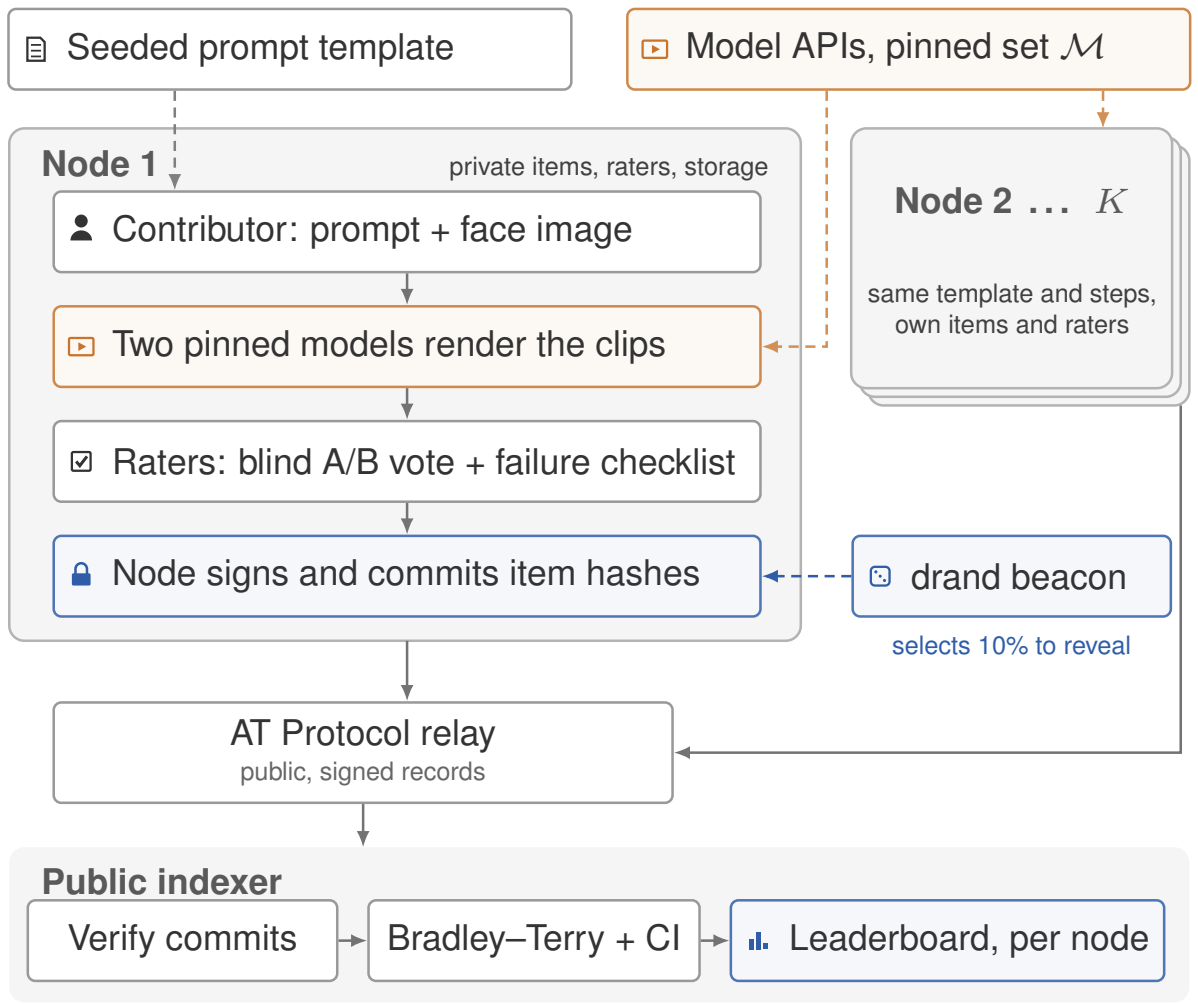

The rapid advancement of generative AI video models has produced systems capable of synthesizing photorealistic video from text prompts and reference images~\cite{cheng2025benchmarking, singer2023makeavideo, blattmann2023stable, brooks2024sora}. As these models become central to creative industries, advertising, and media production, the economic stakes associated with model rankings have grown proportionally. Leaderboard positions directly influence customer acquisition, investment decisions, and public perception of AI capabilities~\cite{liang2023holistic}. This creates strong incentives for model providers to optimize for benchmark performance through means that may not reflect genuine capability improvements.

Centralized benchmarks, where one organization controls both the test data and the evaluation, are open to manipulation. Test prompts leak into training data, by accident~\cite{zhou2023dont, jacovi2023stop} or on purpose, and prompts reused across cycles become part of the training distribution~\cite{kiela2021dynabench}, so providers can overfit to the benchmark without improving general capability~\cite{recht2019imagenet}. The operator may also have a conflict of interest, and in generative video, where evaluation depends on human judgment, the choice of raters and pressure on scoring can bias the results in further ways.

To address these challenges, \citet{cheng2025benchmarking} proposed PeerBench, a federated benchmarking framework that distributes evaluation authority across multiple independent institutions. By requiring each participating node, an evaluation server run by one institution with its own private test items and raters, to contribute unique test data and employing cryptographic commitment schemes with random audits, PeerBench makes benchmark manipulation prohibitively expensive: an adversary would need to compromise all participating institutions simultaneously, and any partial compromise produces detectable score divergence. 

A node could still try to commit only the test cases that favour a particular model, but because all nodes draw from the same prompt template, a cherry-picked subset stands out against the other nodes, costs that node its authority, and can be removed from the leaderboard.

Applied directly to video, with each node writing its own prompts, however, this design resulted in scores that varied widely between nodes (\cref{sec:checklist}). We instead introduce a deterministic, seeded prompt template, from which every node generates its own private test items: the items stay private, yet all nodes draw them from the same distribution, so their results are comparable. We apply this to generative AI video benchmarking—a domain where the need for manipulation-resistant evaluation is particularly acute. Video generation models are evaluated primarily through human perceptual judgments, and the multidimensional nature of video quality (temporal coherence, physical plausibility, identity preservation) makes automated evaluation insufficient~\cite{huang2024vbench, liu2024evalcrafter}. The high cost of video generation inference and human evaluation further concentrates benchmarking power in well-resourced organizations, exacerbating centralization risks.

Our contributions are as follows:
\begin{itemize}
    \item We adapt the federated PeerBench framework to image-to-video generation benchmarking, with private, seed-generated test items held by independent nodes, so that every node runs comparable tests without pooling its data.
    \item We specify a dual evaluation scheme combining blind pairwise preferences (A-\vs-B) that produce Bradley--Terry scores on the Elo scale with an eight-item failure checklist covering prompt following, consistency, stability, and physical plausibility, enabling both relative ranking and diagnosis of specific failures.
    \item We detail the cryptographic commitment and random audit protocol adapted for video artifacts, including hashing of source images and generated videos, signed records, and independent verification by a public indexer.
    \item Using 4,457 pairwise votes and 9,010 checklist ratings, we show that the preference ranking tracks the average failure rate but misses physics failures such as rigid-body collisions, clipping, and impossible body motion.
     
\end{itemize}

\section{Related Work}
\label{sec:related}

This section reviews the progression of image-to-video generation models, examines how current video benchmarks and arenas evaluate them, and discusses the federated protocols that inform our manipulation-resistant design.

\paragraph{Image-to-Video Generation. }

Early image-to-video models such as Stable Video Diffusion~\cite{blattmann2023stable} produced short (14--25 frames), low-resolution clips with flicker and warped geometry. Later systems, including CogVideoX~\cite{yang2025cogvideox}, Kling~\cite{klingomni2025}, Veo~\cite{google_veo2_2024, google2025veo3}, and MiniMax Hailuo~\cite{minimax_h3_2026}, improved resolution, duration, and fidelity, but still show identity drift and implausible physics. \method{} pins six of the most recent systems, which lead current image-to-video leaderboards~\cite{artificial_analysis_2025}: Grok Imagine Video~\cite{grokimagine2026}, MiniMax H3-Max~\cite{zhao2026minimaxh3reasonphysicalworld}, Gemini Omni Flash~v1.1~\cite{google2026geminiomniflash}, FLUX~3~\cite{flux3video2026}, Kling Video~v3 Pro, and Veo~3.1 Lite~\cite{google2026veo31lite}. We pin at most one current model per family, chosen for face-image conditioning, support for six-second clips, and availability through fal.ai or Google AI Studio, and keep the roster small so that every pair collects enough votes to be ranked; Seedance~2.0~\cite{seedance2026} is excluded because its content filter rejects the face images needed to test identity preservation. 
New models can be added as they appear without invalidating earlier results.

\paragraph{Image-to-Video Benchmarks. }
Automated suites such as VBench~\cite{huang2024vbench} score technical dimensions (subject consistency, flicker, motion smoothness) with pretrained vision models, and PhyGenBench~\cite{meng2024phygenbench} checks 27 physical laws with a VLM judge that aligns well with human physics ratings, but neither collects human preferences. The closest prior work is VBench++~\cite{huang2024vbenchpp}, which extends VBench to image-to-video with an adaptive image suite and image-to-video dimensions such as consistency between the input image and the generated video, along with trustworthiness dimensions. Like \method{}, it reports per-dimension failures rather than a single score, and it uses human preference annotations to validate its automatic metrics. The main difference is who controls the evaluation: VBench++ is run by a single group on a public image and prompt suite, while \method{} distributes private test items, human raters, and audit across independent institutions. Crowdsourced arenas such as Artificial Analysis~\cite{artificial_analysis_2025} and Design Arena~\cite{designarena2025} rank models by Elo from blind pairwise votes, but their prompts are public and can leak into training data, a single score obscures the reasons for a model's superiority, and one operator controls the ranking. \method{} collects both blind pairwise votes and an eight-item failure checklist, so the ranking shows where each model fails, while private test items do not leak into the training data.

\paragraph{Federated Benchmarks. }
Federated benchmarks such as MedPerf~\cite{karargyris2023medperf}, FeTS~\cite{pati2021fets}, and FedEval-LLM~\cite{he2024fedevalllm} score models on private data held by independent nodes, but they trust the nodes and rely on automatic metrics or model-based judges. PeerBench~\cite{cheng2025benchmarking} removes this trust: nodes commit to their results with the NoCherry~\cite{nocherry2025} commit–reveal protocol before the drand~\cite{drand2020} beacon selects a random subset for audit. Applied to video, two problems remain: scores vary widely across nodes when each node writes its own prompts, and nodes must prove that the images and videos shown to raters were not swapped. \method{} addresses the first with a shared seeded prompt template, and the second by committing to the hashes of every image and video under RFC~8785~\cite{rfc8785} before the audit.

\Cref{tab:comparison} contrasts the design choices. Each existing benchmark satisfies some of the properties a trustworthy commercial leaderboard needs, but none combines private test items, human judgments, failure-level diagnosis, multiple independent institutions, and an auditable commitment. Arenas collect human pairwise votes but on public prompts under a single operator; automated suites diagnose failures but rely on public prompts and model-based judges; federated medical benchmarks keep data private across institutions but assume honest nodes and score with automatic metrics.

\begin{table}[t]
  \centering
  \footnotesize
  \setlength{\tabcolsep}{3.5pt}
  \caption{Comparison with existing benchmarks. Priv.: private test items; Human: human judgments; Pair.: blind pairwise votes; Diag.: per-failure diagnosis; Fed.: multiple institutions; Audit: commit-reveal audit. $\circ$: partial.}
  \begin{tabular}{@{}l cccccc@{}}
    \toprule
    Benchmark & Priv. & Human & Pair. & Diag. & Fed. & Audit \\
    \midrule
    VBench~\cite{huang2024vbench}                 & \xmark & \pmark & \xmark & \pmark & \xmark & \xmark \\
    VBench++~\cite{huang2024vbenchpp}     & \xmark & \pmark & \pmark & \pmark & \pmark & \xmark \\
    EvalCrafter~\cite{liu2024evalcrafter}         & \xmark & \pmark & \xmark & \pmark & \xmark & \xmark \\
    PhyGenBench~\cite{meng2024phygenbench}        & \xmark & \pmark & \xmark & \pmark & \xmark & \xmark \\
    Artificial Analysis~\cite{artificial_analysis_2025} & \xmark & \cmark & \cmark & \xmark & \xmark & \xmark \\
    Design Arena~\cite{designarena2025}           & \xmark & \cmark & \cmark & \xmark & \xmark & \xmark \\
    MedPerf~\cite{karargyris2023medperf}          & \cmark & \xmark & \xmark & \xmark & \cmark & \xmark \\
    PeerBench~\cite{cheng2025benchmarking}        & \cmark & \pmark & \xmark & \xmark & \cmark & \cmark \\
    \midrule
    \method{} (ours)                              & \cmark & \cmark & \cmark & \cmark & \cmark & \cmark \\
    \bottomrule
  \end{tabular}
  
  \label{tab:comparison}
\end{table}

\section{Methods}
\label{sec:methods}

\method{} combines independent evaluation nodes, a shared procedure for generating private test cases, and two complementary forms of human judgment: blind pairwise preferences and failure-specific assessments. The workflow in \cref{fig:method} connects private evaluations to an auditable public leaderboard. The framework builds on PeerBench~\cite{cheng2025benchmarking} and its NoCherry commit--reveal protocol~\cite{nocherry2025}.

\subsection{Federated Benchmarking Framework}
\label{sec:architecture}

\noindent\textbf{Independent evaluation nodes. } The benchmark is operated by $K$ institutions ($K=5$ in the reported deployment), each running its own evaluation node. Institution $i$ maintains a private test set $\mathcal{T}_i$ of source images and prompts, an evaluator pool $\mathcal{E}_i$, generated videos, and local storage. Nodes follow the same generation and rating procedures but do not pool their test items or raters. Each node signs its evaluation records and publishes them through its AT Protocol repository. A separate public indexer reads these records, computes aggregate and per-node leaderboards, and checks the audit trail. This distributes control of test creation and human scoring while allowing results to be compared across institutions.

\noindent\textbf{Cryptographic commitments. } Once a test case is approved and rated by at least two evaluators other than its author, the node commits to the case and its model responses. SHA-256 hashes of the source-image and video bytes are included in the corresponding structured records, binding each case to its input image and each response to the video that was evaluated. The node signs a commitment containing the ordered case hashes, item count, audit fraction, and beacon information using Ed25519. It registers the commitment with NoCherry before a designated future randomness-beacon round and publishes the registration receipts. This establishes the committed set before the node knows which items will be audited.

\noindent\textbf{Random audit and public verification. } When the designated drand beacon round arrives, its public randomness deterministically selects cases for disclosure, with an audit fraction of $\rho=0.10$ by default. The node reveals each selected case and its model responses. The indexer independently verifies the commitment signature and registration, checks the beacon output and selection, and recomputes hashes from the revealed content. Consequently, a node cannot alter a committed source image or video, or choose which committed cases to disclose, without the inconsistency being detectable. Items not selected for audit remain in the institution's private storage. Please refer to the appendix for further details.

\subsection{Prompt and Test-Case Generation}
\label{sec:prompts}

\noindent\textbf{Shared test prompt template. } Each test case consists of a source face image $x$ and a generation prompt $p$. Early experiments with institution-written, free-form prompts produced substantial variation between nodes. We instead use a deterministic, seeded prompt generator shared by all institutions. A seed and the same generator configuration reproduce the same prompt, while different seeds allow nodes to create distinct private cases following common construction rules. Thus, the benchmark standardizes what is tested without publishing or pooling a fixed test set. Evaluations collected before this shared generator was introduced are excluded from the reported analysis.

\noindent\textbf{Constrained prompt construction. } A prompt combines recurring visual elements, including the subject's shirt colour, a carried object, two background people, and camera movement, with one challenge chosen from physics, gymnastics, actor swap, mirror, and occlusion. The generator samples scenes, colours, objects, balls, occluders, and camera motions from fixed lists. Constraints exclude confusable colours, incompatible objects, unsuitable scenes, and obstacles too small to hide the subject; validation also rejects prompts missing required elements. Prompts state observable events rather than instructions to the video model. The template and a generated occlusion example appear in \cref{fig:prompt_template_example}; in the example, the subject disappears behind an obstacle and reappears, two balls collide, and the background people exchange sides. These events provide concrete conditions for the failure checks. The reported evaluation uses this occlusion challenge.

\noindent\textbf{Reference images and test privacy. } Each case uses a separately generated face image conditioned on age, gender presentation, and ethnicity, yielding 624 attribute combinations in the configured generator. Images are produced through the node's Google image-generation model, which defaults to Gemini~2.5 Flash Image (``Nano Banana''); the particular image model is not stored per case. The benchmark does not publicly release the image or prompt unless the case is selected for audit. Further details are provided in the appendix.

\begin{figure}[t]
    \centering
    \input{figures/prompt_fig}
    \caption{The prompt template (top) and one generated prompt (bottom). The seed fills each slot from a fixed list. This example uses the occlusion challenge, which also stages the ball collision and the background swap (\cref{tab:checklist}).}
    \label{fig:prompt_template_example}
\end{figure}

\subsection{Human Evaluation and Scoring}
\label{sec:evaluation}
\label{sec:checklist}

\noindent\textbf{Adaptive model assignment. } For each case $(x,p)$, the node, rather than the contributor, selects two distinct models from the six pinned models. Pair selection prioritizes models with fewer comparisons or uncertain relative scores, using existing vote counts and outcome variability. Both models receive the same image and prompt, and each is requested to produce a six-second video through its API. This paired design holds the test-case content fixed for the preference judgment. Adaptive assignment changes the number of observations per model pair, not the distribution from which test cases are generated.

\noindent\textbf{Blind human rating. } Evaluators can inspect both the reference face image and the complete prompt, so they can assess identity preservation and whether the requested events occur. Each generated video is shown individually for failure marking; the two videos are then shown together for a preference vote of left, right, or tie. Model identities are concealed, and clip positions are randomized when the comparison opens. Each evaluator votes at most once on a given pair. The player letterboxes without cropping and plays clips muted; native provider output differences are addressed in the Limitations. Rater recruitment and training are described in the appendix.

\noindent\textbf{Failure-specific checklist. } In addition to the preference vote, raters answer the eight binary questions in \cref{tab:checklist}. Four address appearance consistency, missing or duplicated elements, impossible body motion, and clipping. The occlusion prompt also supports checks of hiding and reappearing, ball collision, and background swap, as well as the fidelity of named objects. All eight are used for the occlusion cases in this study. Each question describes a specific visible failure, with a ``yes'' recording that failure; its wording comes from a fixed template filled with attributes of the actual prompt, not from an LLM. Grouped into prompt following, consistency, stability, and physical plausibility, they distinguish concrete defects from overall preference.

\begin{table}[t]
  \centering
  \footnotesize
  \setlength{\tabcolsep}{3pt}
  \caption{Eight failure checks used in the reported evaluation. Each question concerns a concrete event or attribute in the prompt; a ``yes'' indicates a failure.}
  \renewcommand{\arraystretch}{1.1}
  \begin{tabular}{@{}c l l >{\raggedright\arraybackslash}p{0.43\columnwidth}@{}}
    \toprule
    S.No. & Check & Category & Question the rater answers \\
    \midrule
    1 & Face / shirt        & Consistency & Did the main person's face or shirt change? \\
    2 & Missing / duplicate & Stability   & Did anyone or anything vanish or duplicate? \\
    3 & Impossible body     & Physics     & Did the body move in an impossible way? \\
    4 & Clipping            & Physics     & Did a body or object clip through another object? \\
    5 & Hide and reappear   & Prompt      & Did the main person fail to pass behind the obstacle and come out the other side? \\
    6 & Collision           & Physics     & Did the two balls collide unnaturally (pass through, vanish, or not react on impact)? \\
    7 & Background swap     & Prompt      & Did the two people at the sides fail to cross over and swap sides? \\
    8 & Named objects       & Prompt      & Did any named object look wrong, generic, or the wrong size? \\
    \bottomrule
  \end{tabular}
  \label{tab:checklist}
\end{table}

\noindent\textbf{Scores and uncertainty. } The two evaluation outputs are aggregated separately. For each completed checklist, the score is the fraction of checks passed, $s=1-f/8$, where $f$ is the number of marked failures; we also report the failure rate of each check across its ratings. Pairwise votes determine the preference ranking through an L2-regularized Bradley--Terry model, with a tie counted as half a win for each model. Fitted strengths $\theta_m$ are displayed on the Elo scale as $1500+(400/\ln 10)\theta_m$. We calculate 95\% confidence intervals from 500 bootstrap replicates resampled over test cases, preserving ratings associated with each case. Models with insufficient comparisons are marked provisional. Please refer to the appendix for further details.

\section{Analysis}
\label{sec:analysis}

We examine the overall preference ranking, failures on individual checklist items, agreement among raters and institutions, and the relationship between rank and specific failure rates.

\begin{figure*}[t]
    \centering
    \includegraphics[width=\linewidth]{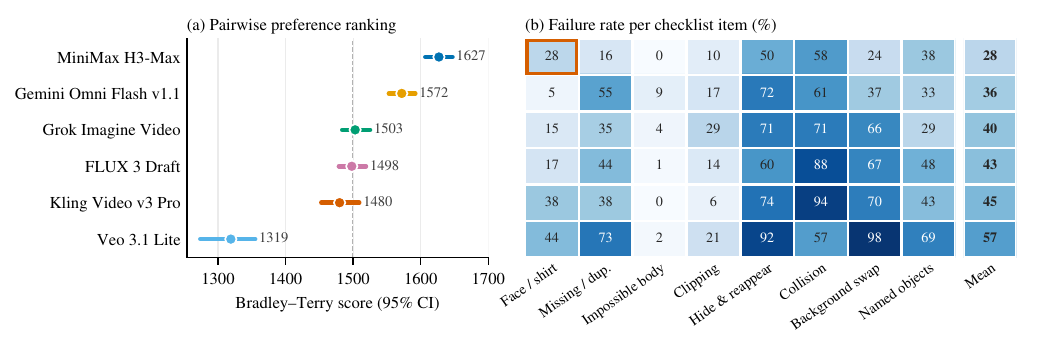}
    \caption{(a) Bradley--Terry scores of the pinned models on the Elo scale. Error bars are 95\% confidence intervals from 500 bootstrap replicates resampled over test cases. (b) Failure rate (\%) of each model on each checklist item, with the mean across items; darker is worse. Rows follow the ranking in (a). The highlighted cell is the face/shirt failure rate of the ranking leader.}
    \label{fig:bt_failure}
\end{figure*}

\subsection{Analysis of the Bradley-Terry Rankings}
\label{sec:analysis:bt_rankings}

The Bradley--Terry ranking on \method{}, shown in \cref{fig:bt_failure}(a), places MiniMax H3-Max first, followed by Gemini Omni Flash~v1.1, Grok Imagine Video, FLUX~3 Draft, Kling Video~v3 Pro, and Veo~3.1 Lite. This order is broadly consistent with public preference arenas. On Artificial Analysis image-to-video boards, MiniMax H3-Max (or the base H3) has repeatedly ranked at or near the top across recent snapshots, with Gemini Omni Flash close behind, Grok in the middle tier, and Kling and Veo lower. Design Arena shows a similar pattern for the MiniMax family on image-to-video. The alignment is unsurprising: all three settings use blind pairwise human votes on short clips and therefore reward overall visual fluency in similar ways.

The conditions differ in ways that can still shift relative standing. Public arenas rely on open prompts that risk training-data leakage and that emphasize general appeal across diverse scenes. \method{} instead uses private, seed-generated templates built around face photos and fixed recurring elements. Under those constraints, the preference order remains similar, but the absolute margins and the reasons models win or lose are not fully visible from the aggregate score alone.

In \cref{sec:analysis:checklist}, we examine those reasons through the failure checklist. The pairwise ranking shows which model raters prefer overall, whereas the checklist shows on which concrete checks (subject consistency, collisions, body motion, etc.) each model actually fails, revealing structure that pure Elo or Bradley--Terry scores conceal.

\subsection{Rankings with Respect to Each Checklist Item}
\label{sec:analysis:checklist}

The overall Bradley-Terry ranking does not match the ranking on individual failure checks. \cref{fig:bt_failure}(b) shows that the models that raters prefer most often are not the models that fail the least often across different items.

MiniMax H3-Max leads the pairwise ranking yet fails the face/shirt consistency check on 28\% of clips, more than five times as often as Gemini Omni Flash~v1.1.
Gemini Omni Flash~v1.1 (5\%) and Grok Imagine Video (15\%) fail this check less often, although both rank below MiniMax H3-Max on overall preference.
The gap is large enough that a model can win most head-to-head comparisons while the main subject’s appearance still drifts between frames.

Rigid-body collisions fail at high rates across every model (57\%--94\%), whereas impossible body motion is rare (0\%--9\%). Clipping sits between these extremes (6\%--29\%).
This pattern matches what specialized physics probes such as PhyGenBench~\cite{meng2024phygenbench} and Physics-IQ~\cite{motamed2025physicsiq} have reported: current models still collapse on simple object interactions even when they produce fluent human motion and high overall preference scores.

The remaining checks separate the models more evenly. Background swap (24\%--98\%), hide-and-reappear (50\%--92\%), and named objects (29\%--69\%) broadly follow the pairwise order, with Veo~3.1 Lite failing most of them. The missing or duplicate objects check is the exception: Here, Gemini Omni Flash~v1.1 has the highest failure rate among the top models (55\%), while MiniMax H3-Max has the lowest (16\%).
Aggregate preferences therefore continue to reward models that look better on average, while the checklist exposes the specific deficits and shows that those deficits are not uniform across the leaderboard.

\subsection{Inter-Annotator and Inter-Node Agreement}
\label{sec:agreement}

\begin{figure}[t]
    \centering
    \includegraphics[width=1.0\linewidth]{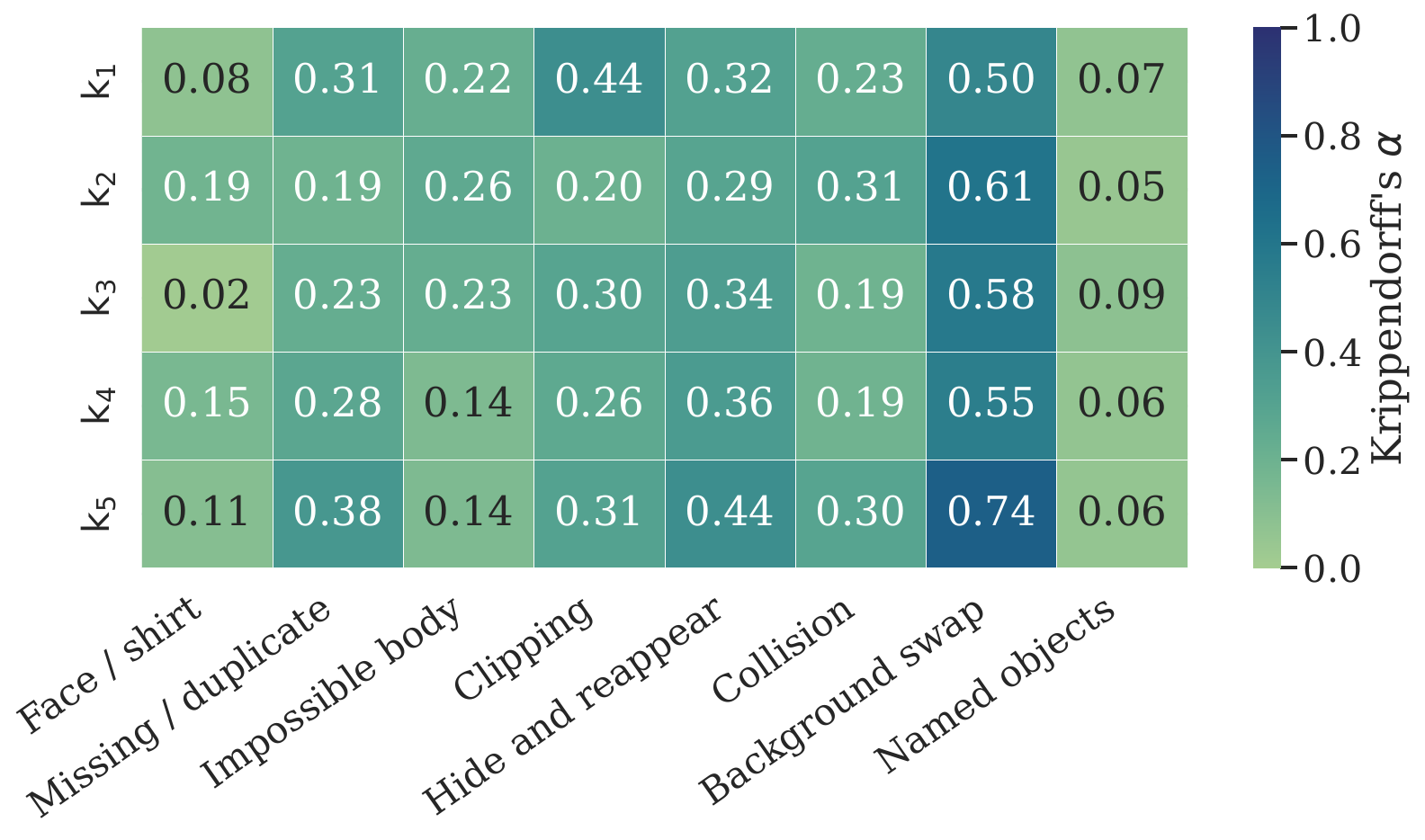}
    \caption{Inter-annotator agreement (Krippendorff's $\alpha$) on each failure checklist item, computed separately within each node $k_1$--$k_5$.}
    \label{fig:inter_node_agreement_heatmap_checklist}
\end{figure}

Individual raters often disagree. 
As observed in \cref{fig:inter_node_agreement_heatmap_checklist}, side-by-side preference agreement is moderate (Krippendorff’s \(\alpha = 0.52\)), and checklist items are weaker: face/shirt consistency is near chance (\(\alpha = 0.12\)) and named objects are similar (\(\alpha = 0.08\)).
Background swap is the most reliable item (\(\alpha = 0.58\)), yet no checklist item reaches the conventional 0.667 threshold. This is expected. Video quality is perceptual, and people notice different defects even when they look at the same clip.

The ranking remains stable anyway. 
When the 56 raters who voted are randomly split into two groups, both groups pick the same worst model in all 300 splits and the same best model in 299; the median rank correlation between groups is 0.94. 
MiniMax H3-Max wins 65\% of its decided votes against Gemini Omni Flash~v1.1, so single votes split, but hundreds of votes still place it first. 
Raters are also self-consistent: they vote for the video on which they themselves marked fewer checklist failures 88\% of the time. Across institutions, pairwise Spearman correlations between node-level rankings range from 0.70 to 1.00.

The low \(\alpha\) values are therefore not noise that undermines the leaderboard. They are the variation the checklist is designed to capture. Face/shirt and collision failures are common and visible, yet people still disagree on borderline cases. Reporting both the aggregate preference ranking and the per-item failure rates (\cref{fig:bt_failure}(b)) makes those disagreements explicit instead of hiding them inside a single Bradley--Terry score. Evaluator provenance, understood here as information about the origin and context of individual judgments, provides a way to investigate this variation. The benchmark already authenticates contributors and collects individual votes and checklist ratings across institutions. Retaining evaluator identities alongside these judgments allows us to examine whether disagreement varies systematically across evaluators and institutions, and whether rankings depend on evaluator composition. This extends the
benchmark's explainability from identifying model-specific failures to examining variation in the human judgments used to evaluate them. 

\subsection{Rank vs.\ Failures}
\label{sec:rank-vs-failures}

\begin{figure}
    \centering
    \includegraphics[width=1.0\linewidth]{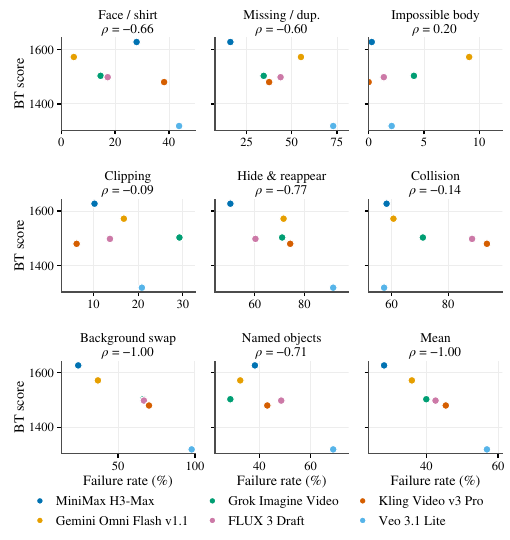}
    \caption{Bradley--Terry score against failure rate for each checklist item. Each point is one model; $\rho$ is the Spearman rank correlation over the six models. A strong negative correlation means that higher-ranked models fail that item less often.}
    \label{fig:correlation_bt_score_failure_checklist}
\end{figure}

The overall Bradley-Terry ranking is not a reliable proxy for every failure mode. \cref{fig:correlation_bt_score_failure_checklist} plots each model’s score against its failure rate on each checklist item. The mean failure rate is perfectly anti-correlated with the ranking (\(\rho = -1.00\)): models that fail less often overall tend to rank higher. The same strong negative relationship appears for background swap (\(\rho = -1.00\)), hide-and-reappear (\(\rho = -0.77\)), and named objects (\(\rho = -0.71\)), and a moderate one for face/shirt consistency (\(\rho = -0.66\)) and missing or duplicate objects (\(\rho = -0.60\)). With only six models, these coefficients are coarse, but the contrast between items is clear.

Clipping, impossible body motion, and collision show essentially no relationship with the ranking (\(|\rho| \leq 0.20\)). A model can sit at the top of the preference leaderboard and still fail rigid-body collisions on more than half of its clips, as MiniMax H3-Max does (58\%). Public arenas that report only an aggregate Elo or Bradley--Terry score therefore cannot tell a user whether a model preserves identity, handles object interactions, or merely looks fluent on average.

The per-check rank comparisons make the practical consequence visible. Rank order shifts once the ranking is recomputed from individual failure rates instead of pairwise votes. A user who needs stable faces or reliable collisions will select a different model than the one that wins the overall preference ranking. The checklist therefore supplies the information needed to choose a model for a specific task rather than accepting the single number that public leaderboards publish. Please refer to the appendix for the corresponding model-wise rank comparisons.

\section{Discussion}
\label{sec:discussion}

We discuss how federation supports trustworthy evaluation, how the benchmark relates to existing video assessments, what model design may explain the observed failures, and the scope of our conclusions.

\subsection{Effectiveness of Federation}
\label{sec:discussion:federation}

The federated architecture fundamentally changes the threat model for benchmark manipulation. In a centralized benchmark, a single point of compromise through data leakage, insider threats, or social engineering can undermine the entire evaluation. In our federated design, the cost of manipulation grows with the number of participating institutions $K$. An adversary would need to compromise independently operated test data, evaluator pools, and audit trails, while avoiding differences between its reported results and those of other nodes. The indexer publishes per-node rankings for such comparisons, although it does not flag divergence automatically.

The same reasoning applies to selective commitment. A node that discards unfavorable cases before committing them can still pass the random audit, but its selected cases may produce a distribution of results that differs from those of other nodes using the shared prompt generator. Such differences can be inspected publicly, and a node found to be manipulating its submissions can be excluded without invalidating the other nodes' records.

\noindent\textbf{Scope of the protection. } \method{} addresses four sources of tampering: leakage and reuse of test items, by keeping cases private and using each prompt once; replacement of rated images or videos, by binding them to signed hashes; selection of cases for disclosure, by using public randomness; and unilateral manipulation of the aggregate ranking, by publishing per-node results for comparison. It does not prevent collusion among institutions, undisclosed filtering before commitment, or providers learning the prompt distribution from inference requests, as discussed under Limitations.

This matters for commercial video generation, where leaderboard positions affect customer acquisition and enterprise adoption, creating incentives to influence centrally controlled assessments. The federated design distributes that control rather than concentrating it in one operator.

Per-institution results also provide diagnostic value. Legitimate differences across nodes may indicate variations in performance across scene types or evaluator populations, offering information that an aggregate score alone cannot show.

\subsection{Comparison with Existing Video Benchmarks}
\label{sec:discussion:benchmarks}

Existing video generation benchmarks such as VBench~\cite{huang2024vbench}, EvalCrafter~\cite{liu2024evalcrafter}, and FETV~\cite{liu2023fetv} provide valuable evaluation frameworks but operate under centralized control. Their test prompts are publicly available, enabling both legitimate benchmarking and potential optimization toward specific prompt distributions. Chatbot Arena~\cite{chiang2024chatbot} pioneered blind pairwise evaluation with Elo ratings for language models, but its extension to video generation remains centralized.

The protocol also shows measurable benefits in our deployment. Replacing free-form prompts with the seeded template reduced the tie rate from 28.2\% to 15.3\% (see \cref{sec:prompts}), so votes became more decisive. Rankings agree across independently operated nodes, with pairwise Spearman correlations between node-level rankings of 0.70--1.00, and remain stable when raters are split into random halves (median rank correlation 0.94; see \cref{sec:agreement}). Finally, raters prefer the clip on which they marked fewer checklist failures 88\% of the time, linking the diagnosis directly to the preference signal. A matched-sample comparison of inter-node variation under free-form and seeded prompts would provide a more direct test of the standardization effect. Please refer to the appendix for the analysis.

Our approach is complementary to prior efforts: the evaluation dimensions and scoring methodology can incorporate insights from existing benchmarks, while the federated infrastructure distributes evaluation control and supports independent auditing. Participating institutions may also adopt prompt categories aligned with VBench's evaluation dimensions, enabling cross-benchmark comparisons without publishing individual private test cases.

\subsection{Architecture and Failure Modes}
\label{sec:discussion:architecture}

Prior work suggests that design choices shape the errors a model makes: in PhysicsGen~\cite{spitznagel2025physicsgen}, convolutional and variational autoencoders blurred bouncing-ball predictions, while diffusion models added or dropped objects. Public documentation of the tested endpoints is only partial. Veo~3.1 Lite builds on the latent-diffusion transformer of Veo~3~\cite{google2026veo31lite,google2025veo3}, Gemini Omni Flash is a multimodal transformer~\cite{google2026geminiomniflash}, and FLUX~3 is a joint image, video, and audio model~\cite{flux3video2026}. Our results, with frequent collision failures (57\%--94\%), rare impossible body motion (0\%--9\%), and identity differences among top models, therefore identify distinct weaknesses but cannot attribute them to a specific architecture component. The checklist provides a basis for testing such explanations once comparable details are disclosed.

\subsection{Limitations}
\label{sec:discussion:limitations}

Federation reduces reliance on any one operator, but its protection depends on the participating institutions being genuinely independent. Our deployment contains five nodes; collusion remains possible, so verifying node independence is important as the network expands. Human judgments also vary across evaluators, particularly for borderline failures, despite blind comparisons, shared prompts, and the rating guide. Nevertheless, the preference ranking remains stable across rater splits and institutions (\cref{sec:agreement}), and authenticated evaluator records allow this disagreement to be studied.

The audit provides a different form of assurance: it verifies that disclosed images and videos match prior commitments, while a public randomness beacon determines which cases are inspected. It cannot establish whether a node omitted cases before commitment; publishing per-node results makes unusual reporting patterns open to scrutiny, but does not by itself prove their cause. Auditing also reveals a fraction of private cases ($\rho=0.10$ by default), while inference providers necessarily receive the source image and prompt, exposing some test content and potentially the shared prompt distribution. However, the generator supports over a billion raw prompt combinations before applying validity constraints, with 624 face-attribute configurations and independently generated face images introducing further variation. This diversity, together with continuous generation of fresh private cases, makes exhaustive fine-tuning on individual test cases substantially less practical than exploiting a small, fixed test set, although adaptation to the shared prompt structure remains possible.

Finally, commercial APIs do not return fully standardized outputs even when given the same target duration. Across 1,805 clips, delivered lengths ranged from approximately 5 to 8 seconds and aspect ratios varied between square and 16:9; all clips were 24~fps, displayed muted with letterboxing rather than cropping, and provider watermarks, including SynthID, were retained. These differences may affect preferences, although both models in each pair receive the same source image and prompt. Our findings concern six image-to-video models evaluated on the occlusion challenge; other tasks and challenge types require further evaluation, while human rating necessarily slows leaderboard updates.

\subsection{Broader Implications}

The methodology presented here extends beyond video generation. Any AI benchmark where manipulation incentives exist and evaluation requires human judgment-including image generation, audio synthesis, and interactive AI systems-can benefit from federated evaluation. As AI systems become more economically consequential, we anticipate that manipulation-resistant benchmarking will transition from a research concern to a regulatory requirement.

The federated approach also aligns with emerging data governance frameworks that emphasize distributed control and institutional accountability. By design, no single entity controls the benchmark, reducing regulatory risk and increasing stakeholder trust in published rankings.

\section{Conclusion}
\label{sec:conclusion}

Existing image-to-video leaderboards often rely on public test prompts and centralized evaluations, making their rankings difficult to audit and insufficient to understand where models actually fail. We address these challenges with \method{}, a federated benchmarking framework that combines independently generated private test cases, a shared seeded prompt template, blind human preferences, and an eight-item failure checklist with cryptographic commitments and publicly verifiable random audits.

Across 4,457 pairwise votes and 9,010 checklist ratings, we find that the overall preference ranking remains stable across institutions and independent rater splits, yet conceals important differences in model behavior. Although the ranking closely tracks the average failure rate, it does not consistently reflect individual failure modes. Notably, the highest-ranked model fails the face/shirt consistency check on 28\% of clips, compared with only 5\% for the runner-up, while collision failure rates remain high across all six models (57\%--94\%). These findings demonstrate that a reliable preference ranking alone is insufficient to characterize model capabilities or guide model selection for specific tasks. By combining distributed evaluation, independent auditability, and failure-level diagnosis, \method{} establishes a framework for trustworthy and interpretable generative video benchmarking, moving beyond simply identifying which model is preferred to understanding where and why models fail.

\noindent\textbf{Future work. } We plan to expand \method{} to evaluate a broader range of image-to-video models and extend the framework to other generative modalities, including text-to-video and text-to-image generation, with corresponding task-specific evaluation criteria.

\section*{LLM Usage Statement}
We used LLM agents, including Grok, Gemini, ChatGPT, and Claude (collectively referred to as LLM agents), to refine author-developed research ideas, manuscript text, related work and citations, and author-written plotting code. LLM agents were also used through iterative prompting to generate and revise portions of the implementation, experimental workflows, data preparation, and analysis code. The authors defined the research direction and methodology, contributed original code, and reviewed, tested, and modified LLM-generated outputs. All reported results, references, and conclusions were verified by the authors, who retain full responsibility for the work.

{
    \small
    \bibliographystyle{ieeenat_fullname}
    \bibliography{main}
}

\clearpage
\setcounter{page}{1}
\maketitlesupplementary
\appendix
\crefalias{section}{appendix}
\crefalias{subsection}{appendix}
\crefalias{subsubsection}{appendix}

This supplement contains the following:

\begin{itemize}[itemsep=0.35em,topsep=0.4em]
\item \cref{app:methods} \textbf{Supplementary method details.} Records, sampling, rating conditions, and the calculations behind the published scores.
\begin{itemize}[itemsep=0.25em,topsep=0.25em]
\item \cref{app:commitments} \textbf{Federated records and commitments.} How a node hashes a test case and registers the committed set before the audit draw.
\item \cref{app:audit} \textbf{Public randomness, selection, and verification.} How the beacon selects cases and how the indexer checks the disclosure.
\item \cref{app:promptgen} \textbf{Prompt generator and source images.} The seeded template, the face-image settings, and what is held back from the public record.
\item \cref{app:playback} \textbf{Inference and playback.} How pairs are assigned, and the native video the rater actually sees.
\item \cref{app:raters} \textbf{Rater recruitment and the rating screen.} Who rated, and the conditions of a blind comparison.
\item \cref{app:scoring} \textbf{Checklist scores and the Bradley--Terry fit.} The score formulas, the bootstrap, and which rows enter the reported totals.
\item \cref{app:contributors} \textbf{Contributors by node.} Anonymous counts of votes and checklist ratings on $k_1$--$k_5$.
\end{itemize}
\item \cref{app:ranks} \textbf{Model-wise rank comparisons.} Where the pairwise order and the per-check failure order disagree.
\item \cref{app:matched} \textbf{Pilot observations motivating prompt standardization.} Early inter-node ranking differences, prompt sensitivity, and tie-rate changes following the introduction of the shared seeded template.
\item \cref{app:prompts} \textbf{Distribution of publicly revealed prompts.} Embeddings of the audit sample, and the overlap across $k_1$--$k_5$.
\item \cref{app:attacks} \textbf{Manipulation resistance under simulated attacks.} Dishonest raters, coordinated manipulation, fabricated nodes, and selective withholding of unfavorable cases.
\begin{itemize}[itemsep=0.25em,topsep=0.25em]
\item \cref{app:attacks:setup} \textbf{Data and attack protocol.} The collected votes, simulated attackers, and evaluation setup.
\item \cref{app:attacks:checks} \textbf{Detection checks and calibration.} Rater-level and node-level checks, including their behavior on unattacked votes.
\item \cref{app:attacks:raters} \textbf{Dishonest and coordinated raters.} The effects of careless voting and coordinated model recognition on the leaderboard.
\item \cref{app:attacks:fakenode} \textbf{Fabricated votes from a new node.} How invented evaluations affect model scores and how cross-node comparisons detect them.
\item \cref{app:attacks:withhold} \textbf{Selective withholding of losing cases.} The effects of removing unfavorable evaluations and the consequences of excluding flagged nodes.
\item \cref{app:attacks:reading} \textbf{Manipulation resistance findings.} What the attacks demonstrate about federation, and where its protection depends on further checks.
\end{itemize}
\item \cref{app:interface} \textbf{Rating interface.} The screens used to mark failures, read the prompt, and see the reference face.
\end{itemize}

\section{Supplementary Method Details}
\label{app:methods}

\cref{app:methods} specifies the records, sampling rules, rating conditions, and statistical calculations needed to reproduce the evaluation. The following subsections state how the deployment recorded it.

\subsection{Federated Records and Commitments}
\label{app:commitments}

\cref{app:commitments} states what a node signs and when a case becomes eligible for that signature. The commit--reveal pattern is that of PeerBench~\cite{cheng2025benchmarking}. Each of $k_1$--$k_5$ keeps its own test cases, rater pool, model calls, and media store. The nodes follow the same generation and rating procedure and do not pool items or raters. A contributor authenticates with a decentralized identifier, and the node decides which identifiers may submit ratings. The node signs its evaluation records and publishes them through its AT Protocol repository. A public indexer reads the signed records and computes the global and per-node statistics. Raw media and test-case text stay on the node unless the audit selects that case.

Test cases and model responses are structured objects with reproducible hashes. For an object $o$,
\begin{equation}
 h(o)=\operatorname{SHA-256}(\operatorname{JCS}(o)),
\end{equation}
where $\operatorname{JCS}$ denotes the JSON Canonicalization Scheme~\cite{rfc8785}. Source images and videos are hashed from their raw bytes with SHA-256, and those digests are fields of the structured objects before the objects themselves are hashed. The test-case hash therefore binds the source image, and each response hash binds the video that was rated. Replacing a file after rating changes the digest required to reproduce the commitment.

A case can be committed only after it has been approved and rated by at least two evaluators other than the case author. The commitment payload contains the ordered test-case hashes, the item count, the audit fraction $\rho$ (0.10 unless a node sets another value), the randomness-beacon identifier, a timestamp, the signer's public key, and the protocol identifier. The node signs this payload with Ed25519 and hashes it to obtain the commitment identifier. Several NoCherry~\cite{nocherry2025} servers register that identifier, assign a future beacon round, and return timestamped receipts, which are published with the commitment. The signing key is a \texttt{did:key} with the Ed25519 multicodec prefix \texttt{0xed01} and base58btc encoding. The same public key may also be published in the node's identity document. The signature and the receipts establish who signed and that the registration preceded the beacon round.

\subsection{Public Randomness, Selection, and Verification}
\label{app:audit}

\cref{app:audit} states how the disclosed subset is chosen and how a third party checks it. The audit uses the drand~\cite{drand2020} quicknet beacon, scheme \texttt{bls-unchained-g1-rfc9380} on BLS12-381, with a round every three seconds. Registration names a future round, so the randomness does not exist when the commitment is submitted. A node therefore cannot choose the disclosed cases after seeing the draw.

For a batch of $n\geq 2$ committed cases the indexer selects $k=\lceil\rho n\rceil$ items by a partial Fisher--Yates shuffle. The HMAC-SHA256 key $K$ is the beacon randomness decoded from hexadecimal. The indexer does not hash those bytes again before the draw. For index $i=0,\ldots,k-1$, the 64-bit draw is
\begin{equation}
 r_i=\operatorname{LE}_{64}\!\left(
  \operatorname{HMAC\text{-}SHA256}
  (K,\operatorname{LE}_{64}(i))[0\!:\!8]
 \right),
\end{equation}
and the swap index is $j=i+(r_i \bmod (n-i))$. $\operatorname{LE}_{64}$ is little-endian encoding or decoding of an unsigned 64-bit integer, and $[0\!:\!8]$ keeps the first eight bytes of the HMAC output. The shuffle exchanges positions $i$ and $j$. The selected items are the first $k$ entries after those swaps. The ceiling rounds the audit count upward, so a batch of at least two cases yields at least one selected item when $\rho>0$.

A commitment that contains one case is not forced open by the ceiling rule. The message is the commitment-hash string followed immediately by the item-hash string. Let $h_{\mathrm{commit}}$ be that commitment hash and $h_{\mathrm{item}}$ the case hash. The draw is the little-endian unsigned 64-bit integer in the first eight bytes of $\operatorname{HMAC\text{-}SHA256}(K,h_{\mathrm{commit}}\|h_{\mathrm{item}})$. The indexer converts $2^{64}$ to a floating-point number, multiplies by the reveal probability, and keeps the integer part. The case is selected when the draw is strictly smaller than that threshold. A single committed case is therefore disclosed with probability about $\rho$, not with probability one. For each selected case the node provides the test case and the model responses so that the hashes can be recomputed.

The indexer checks the registration and the revealed hashes. It recomputes the hash of the commitment payload and verifies the Ed25519 signature. It checks the beacon round, the randomness, and the beacon signature against the public drand record. It replays the selection above and compares the result with the declared reveal set. It checks that every revealed item hash belongs to that set. These checks establish that the registered set and the disclosed sample were not altered. They do not require the unselected cases to be public.

\subsection{Prompt Generator and Source Images}
\label{app:promptgen}

\cref{app:promptgen} states how a prompt and a reference face are produced, and what stays private. Early collection used prompts written at each node. The reported analysis uses a deterministic generator shared by all five nodes. A seed and a fixed configuration reproduce the same prompt. A different seed produces a different private case from the same construction rules. The items stay private, and they are still drawn from one distribution. \cref{fig:prompt_template_example} shows the template and one occlusion example. Evaluations collected before this generator was introduced are excluded from the reported totals, to enable a fair and standardized comparison. %

The generator fills a fixed template from fixed lists: 25 scenes, 12 shirt colours, 9 carried objects, 13 ball descriptions, 40 occluder descriptions, and 5 camera movements. It supports five challenge types: physics, gymnastics, actor swap, mirror, and occlusion, with only occlusion being the currently evaluated challenge type and others remain future work. Recurring elements are the shirt, a carried object, two background people, and a camera movement. The generator rejects confusable colours, incompatible object combinations, unsuitable scenes, and occluders that are too narrow or too low to hide the subject. A validator rejects a prompt that is missing a required element. Reproducing a prompt requires the same seed and the same configuration, not only the same sentence frame. The prompt states observable events. It is not an instruction written for a particular video model, and no language model writes the rater-facing questions.

The reported labels use the occlusion challenge only. That prompt requires the subject to pass behind an obstacle and reappear, two balls to collide, and the two background people to cross and exchange sides. Those events are the occlusion, collision, and background-swap checks in \cref{tab:checklist}. The shirt, the carried object, and the other recurring details support the other five checks. 
The other four challenge types are implemented but have
not been evaluated in this study; they remain future work.
The eight-item evaluation is a result for the occlusion challenge, not a measured result for all possible challenge types.

Each case uses a separately generated face, conditioned on age, gender presentation, and ethnicity. The configured generator contains 624 such attribute combinations. The image model supplies the remaining appearance. The default image model is Gemini~2.5 Flash Image (``Nano Banana''). The image-model identifier is not stored on the case, so the default cannot be attributed to every stored image. The prompt and the source-image reference are saved as a draft. A contributor may generate at most ten prompts in 24 hours and may keep at most ten drafts open. The image and the prompt are not released publicly unless the case is selected for audit.

\subsection{Inference and Playback}
\label{app:playback}

\cref{app:playback} states which models are called and what the rater sees.
For each case, the node, not the contributor, selects two
distinct models from the six pinned models:
MiniMax H3-Max (\path{minimax/h3-max/image-to-video}),
Gemini Omni Flash v1.1
(\path{google/gemini-omni-flash/v1.1/image-to-video}),
Grok Imagine Video
(\path{xai/grok-imagine-video/image-to-video}),
FLUX~3 Draft
(\path{blackforestlabs/flux-3/image-to-video/draft}),
Kling Video v3 Pro
(\path{fal-ai/kling-video/v3/pro/image-to-video}),
and Veo~3.1 Lite
(\path{veo-3.1-lite-generate-preview}).
The node prefers pairs fewer raters have voted on or pairs whose win rate is still uncertain. In the node code that weight is the drop in the pair's standard error from one more vote. A win counts as 1 and a tie as one half. Each pair is given one pseudo-win and one pseudo-loss, the variance is held at least at 0.001, and the draw keeps a uniform floor of 0.2. That changes how many comparisons each pair receives. It does not change the distribution from which the image and the prompt are drawn. Both models receive the same reference image and the same prompt, with a requested duration of six seconds.

The six-second request does not produce identical files. As reported earlier, 1,805 delivered clips, with durations from about 5 to 8 seconds, all at 24~fps. The player letterboxes the clip and plays it without audio (by default, however the audio can be unmuted), and the benchmark does not strip provider watermarks, including SynthID. The released tables do not store duration or pixel size for each clip, so the durations cannot be broken down past the reported range of about 5 to 8 seconds. The two clips in a pair are generated from the same source image and the same prompt, so the vote compares the two models.

\subsection{Rater Recruitment and the Rating Screen}
\label{app:raters}

\cref{app:raters} states who the raters were and how a comparison is shown. There are two groups. Unpaid PhD and postdoctoral research contributors were recruited through LinkedIn and email and were offered co-authorship. Paid external raters were recruited through Upwork (\url{www.upwork.com}). %
Each paid rater received a written rating guide and
completed a paid, reviewed 15-minute trial designed
to identify inattentive or random voting. The paid raters' work was also reviewed later on the same criteria.

A contributor may rate a case they submitted or a case submitted by someone else. The rater can open the source face and the full prompt, then watches each clip alone and marks checklist failures, then sees the two clips together and votes left, right, or tie. Model identities are hidden. The left/right assignment is randomized once when the screen opens and is not the canonical order stored in the vote record. Each rater contributes at most one vote on a given pair. The node signs the resulting records and publishes them. The separate requirement of two non-author ratings is what makes a case eligible for commitment, as stated in \cref{app:commitments}. \cref{app:interface} shows the screens.

\subsubsection{Instructions Provided to Raters}
\label{app:rater-instructions}

To ensure a consistent evaluation procedure across nodes,
raters were provided with written instructions explaining
how to assess individual videos and make pairwise
preference judgments. The instructions emphasized that
raters should evaluate the presence of specific failures
before selecting their preferred video, while considering
the severity of those failures rather than simply counting
them. They also described when contributors could generate
additional test cases. An excerpt from the rating guide
is reproduced below:

\begin{tcolorbox}[
    enhanced,
    breakable,
    colback=black!3,
    colframe=black!50,
    boxrule=0.5pt,
    arc=1mm,
    left=6pt,
    right=6pt,
    top=5pt,
    bottom=5pt,
    fonttitle=\bfseries,
    title={Rating Guide: Instructions to Evaluators},
    fontupper=\footnotesize
]

\textbf{HOW TO RATE}

Go to \emph{Review}, then ``Review others''.
Each pair has two short video clips.

\begin{enumerate}[leftmargin=*, itemsep=0.4em]

    \item Watch each clip and mark what went wrong
    using the checklist on the right:

    Face / shirt, Missing / duplicate,
    Impossible body, Clipping, Hide and reappear,
    Collision, Background swap, and Named objects.

    You do not need to read the entire prompt.
    Hover over a checklist item to see exactly
    what to check, including the relevant colours
    and objects.

    If nothing is wrong, select ``Looks clean''.

    \item After evaluating both clips, choose the
    better one (``A'', ``Same'', or ``B'').

    Do not simply count the marked failures.
    Choose the clip that looks more like a real video.
    One major mistake can be worse than several
    minor ones.

    Select ``Same'' only if you genuinely cannot
    choose between the two clips.

\end{enumerate}

\medskip
\textbf{ONLY IF THERE IS NOTHING LEFT TO RATE}

Generate new videos only when ``Review others''
has no videos remaining.

Go to \emph{Generate}, set ``Prompts'' to 4
(the maximum per batch; each prompt generates
one pair of videos), and start generation.

Once the videos are ready, evaluate them once
under \emph{Review} $\rightarrow$ ``My drafts''.
Afterward, they become available to other raters.

\end{tcolorbox}

\subsection{Checklist Scores and the Bradley--Terry Fit}
\label{app:scoring}

\cref{app:scoring} states how a checklist becomes a score and how votes become the ranking. The reported evaluation uses the eight checks in \cref{tab:checklist}. A ``yes'' records that the failure was seen. The question text is a fixed template whose slots are filled from the prompt. No language model writes those questions. For one completed checklist with $f$ failures marked out of eight,
\begin{equation}
 s=1-\frac{f}{8}.
\end{equation}
The per-check failure rate is the fraction of ratings of that check that are marked failed. 

Pairwise votes are fit with an L2-regularized Bradley--Terry model. A tie counts as half a win for each model. The fit accepts unequal numbers of comparisons across pairs. Fitted strength $\theta_m$ is shown on the Elo scale as
\begin{equation}
 \mathrm{score}_m=1500+\frac{400}{\ln 10}\,\theta_m.
\end{equation}
The intervals in the main text come from 500 bootstrap replicates. Each replicate resamples test cases with replacement, keeps the votes on each drawn case, and refits the L2-regularized Bradley--Terry model at regularization 0.1. The recorded bounds are the quantiles of those refitted scores at the 0.95 level stored with the method. 

\subsection{Contributors by Node}
\label{app:contributors}

\cref{app:contributors} counts raters without naming them. \cref{tab:node-effort} is the per-node total under the filters of \cref{app:scoring}. \cref{tab:raters-ab,tab:raters-cd} list every rater on that node as ``rater 1'', ``rater 2'', and so on, sorted by votes and then by checklist ratings. Raters with the same two counts are ordered arbitrarily. The label is not a stable identifier and is not shared across nodes, and already used here for anonymity, the system itself uses the BlueSky handles as identifiers. No rater appears on two of $k_1$--$k_5$, so the rows do not link a person across nodes. Counts are contributions.

\begin{table}[h]
  \centering
  \footnotesize
  \caption{Raters, pairwise votes, and checklist ratings on each node. Votes are the 4,457 occlusion comparisons defined in \cref{app:scoring}. Ratings are the 9,010 checklist ratings of the six pinned models. A rater is counted on the node that published the record.}
  \label{tab:node-effort}
  \begin{tabular}{@{}lrrr@{}}
    \toprule
    Node & Raters & Votes & Checklist ratings \\
    \midrule
    $k_1$ & 12 & 1{,}142 & 2{,}286 \\
    $k_2$ &  8 &    798 & 1{,}595 \\
    $k_3$ & 19 &    987 & 2{,}029 \\
    $k_4$ & 15 & 1{,}021 & 2{,}084 \\
    $k_5$ &  5 &    509 & 1{,}016 \\
    \midrule
    All   & 59 & 4{,}457 & 9{,}010 \\
    \bottomrule
  \end{tabular}
\end{table}

\begin{table}[h]
  \centering
  \scriptsize
  \setlength{\tabcolsep}{3.5pt}
  \caption{Anonymous raters on $k_1$, $k_2$, and $k_5$, with the same filters as \cref{tab:node-effort}. Equal counts are ordered arbitrarily.}
  \label{tab:raters-ab}
  \begin{tabular}{@{}llrr llrr llrr@{}}
    \toprule
    \multicolumn{4}{c}{$k_1$} & \multicolumn{4}{c}{$k_2$} & \multicolumn{4}{c}{$k_5$} \\
    \cmidrule(lr){1-4} \cmidrule(lr){5-8} \cmidrule(lr){9-12}
    & Rater & Votes & Checks & & Rater & Votes & Checks & & Rater & Votes & Checks \\
    \midrule
    & 1 & 187 & 374 & & 1 & 100 & 200 & & 1 & 103 & 206 \\
    & 2 & 124 & 246 & & 2 & 100 & 200 & & 2 & 103 & 204 \\
    & 3 & 119 & 238 & & 3 & 100 & 200 & & 3 & 102 & 204 \\
    & 4 & 104 & 208 & & 4 & 100 & 200 & & 4 & 101 & 202 \\
    & 5 & 102 & 204 & & 5 & 100 & 200 & & 5 & 100 & 200 \\
    & 6 & 101 & 202 & & 6 & 100 & 200 & &   &     &     \\
    & 7 & 101 & 202 & & 7 & 100 & 199 & &   &     &     \\
    & 8 & 100 & 200 & & 8 &  98 & 196 & &   &     &     \\
    & 9 & 100 & 200 & &   &     &     & &   &     &     \\
    & 10 & 100 & 200 & &  &     &     & &   &     &     \\
    & 11 &   2 &   8 & &  &     &     & &   &     &     \\
    & 12 &   2 &   4 & &  &     &     & &   &     &     \\
    \bottomrule
  \end{tabular}
\end{table}

\begin{table}[h]
  \centering
  \scriptsize
  \setlength{\tabcolsep}{3.5pt}
  \caption{Anonymous raters on $k_3$ and $k_4$, with the same filters as \cref{tab:node-effort}. Rows with zero votes are raters who submitted checklist ratings and no occlusion vote. Equal counts are ordered arbitrarily.}
  \label{tab:raters-cd}
  \begin{tabular}{@{}llrr llrr@{}}
    \toprule
    \multicolumn{4}{c}{$k_3$} & \multicolumn{4}{c}{$k_4$} \\
    \cmidrule(lr){1-4} \cmidrule(lr){5-8}
    & Rater & Votes & Checks & & Rater & Votes & Checks \\
    \midrule
    & 1 & 201 & 396 & & 1 & 221 & 440 \\
    & 2 & 201 & 396 & & 2 & 219 & 436 \\
    & 3 & 149 & 298 & & 3 & 120 & 238 \\
    & 4 & 140 & 280 & & 4 & 115 & 235 \\
    & 5 & 113 & 226 & & 5 & 112 & 224 \\
    & 6 &  88 & 186 & & 6 & 104 & 208 \\
    & 7 &  36 &  99 & & 7 &  96 & 196 \\
    & 8 &  16 &  32 & & 8 &  14 &  43 \\
    & 9 &   9 &  32 & & 9 &   9 &  23 \\
    & 10 &  9 &  19 & & 10 &  5 &  16 \\
    & 11 &  9 &  18 & & 11 &  4 &  11 \\
    & 12 &  8 &  18 & & 12 &  2 &   4 \\
    & 13 &  3 &   6 & & 13 &  0 &   5 \\
    & 14 &  2 &  13 & & 14 &  0 &   4 \\
    & 15 &  1 &   4 & & 15 &  0 &   1 \\
    & 16 &  1 &   2 & &    &    &     \\
    & 17 &  1 &   2 & &    &    &     \\
    & 18 &  0 &   1 & &    &    &     \\
    & 19 &  0 &   1 & &    &    &     \\
    \bottomrule
  \end{tabular}
\end{table}

The five checklist-only rows, two on $k_3$ and three on $k_4$, are why \cref{tab:node-effort} has 59 raters while the occlusion votes come from 56. Every rater who voted in that occlusion set also has at least one checklist rating on the same node.

\section{Model-wise Rank Comparisons}
\label{app:ranks}

\begin{figure}[t]
  \centering
  \includegraphics[width=0.98\linewidth]{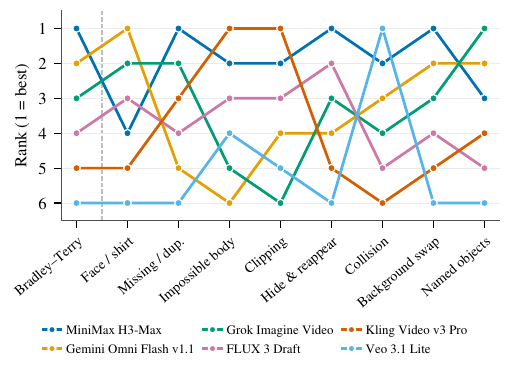}
  \caption{Rank of each model under the Bradley--Terry score and under the failure rate of each checklist item. Rank 1 is best. On a checklist item, best means the lowest failure rate. Crossing lines are rank reversals.}
  \label{fig:rank-reversal}
\end{figure}

\cref{app:ranks} is the per-check rank comparison referred to from the main text. \cref{fig:rank-reversal} plots, for each model, its Bradley--Terry rank and its rank on each checklist item. Rank 1 is best. On a failure check, best means the lowest failure rate. A line that crosses another line is a rank reversal: the model a rater would pick from the preference score is not the model with the lowest rate on that check.

Two reversals are the ones the main text highlights. On face/shirt consistency the failure rates in the frozen table are 4.7\% for Gemini Omni Flash v1.1, 14.6\% for Grok Imagine Video, 17.3\% for FLUX~3 Draft, 28.0\% for MiniMax H3-Max, 38.2\% for Kling Video v3 Pro, and 43.8\% for Veo~3.1 Lite. MiniMax H3-Max is first in the pairwise ranking and fourth on this check. Gemini Omni Flash v1.1 is second in the pairwise ranking and first on this check. A user who needs the face and the shirt to stay stable is not served by reading only the preference score.

Collision puts the models in a different order from the preference score, and the preference order still does not say which model fails fewer collisions. The main text reports collision failures from 57\% to 94\%. In the frozen table the lowest rate is Veo~3.1 Lite at 57.3\% and the highest is Kling Video v3 Pro at 93.8\%. MiniMax H3-Max is at 58.2\%, which the main text reports as 58\%. The 57.3\% and 58.2\% figures are a point ordering of Veo~3.1 Lite and MiniMax H3-Max. Veo~3.1 Lite moves from last in the pairwise ranking to first on collision. Kling Video v3 Pro moves from fifth to last. The lines cross in \cref{fig:rank-reversal}. The same figure shows the other six checks. Background swap matches the pairwise order. Hide-and-reappear does not match the pairwise order. Named objects do not match the pairwise order. Clipping, impossible body motion, and missing or duplicate objects do not match it either.

\section{Pilot Observations Motivating Prompt Standardization}
\label{app:matched}
As noted in the main text, a matched-sample comparison
would offer a more direct test of the effect of prompt
standardization. Since the pilot and standardized
evaluations differ in their participating nodes and
model sets, we instead examine the observed changes
in node-level rankings and voting behaviour as
descriptive evidence motivating the shared generator.
Our first deployment allowed each node to author its own prompts. We subsequently
introduced the shared seeded generator to give independently operated nodes a
common test-case construction rule, without requiring them to disclose or reuse
the same test cases. We examine the pilot records to illustrate this design
decision. 
We compare the evaluations collected before and after
the introduction of the shared prompt generator to
illustrate how standardization affected the benchmark
during its development.

The early period (before prompt template standardization) contains 232 human votes over 39 distinct test cases.
Of these, 162 votes on 28 cases came from an additional pilot-only node,
denoted $k_{\mathrm{pilot}}$, and 65 votes on seven cases from $k_3$. The
remaining five votes on $k_1$ and $k_4$ are too few to yield useful node
rankings; $k_{\mathrm{pilot}}$ is not one of the final $k_1$--$k_5$ nodes.
Both substantive pilot nodes evaluated the same six historical models.

\cref{tab:pilot-node-ranks} shows their separately fitted Bradley--Terry
rankings (ties count as half a win for each model, following the indexer's
fitting convention). The two nodes agree on the first two models, but reorder
the remaining four: for example, Veo~3.1 Lite ranks sixth at
$k_{\mathrm{pilot}}$ and third at $k_3$. Across all six models, the
between-node Spearman rank correlation is $\rho=0.49$. Some variation is also
visible within a node across its own test cases: at $k_{\mathrm{pilot}}$,
among the four cases receiving at least two decisive Grok--Kling votes, Grok
won the case-level majority in three and Kling in one. These small pilot
samples illustrate sensitivity to the case mixture; they do not isolate
prompt choice from rater variation or sampling noise.

\begin{table}[t]
  \centering
  \footnotesize
  \caption{Ranks on the same six historical models during the independently
    authored-prompt pilot (before prompt template standardization). The two columns are
    fitted independently from 162 votes at $k_{\mathrm{pilot}}$ and 65 at
    $k_3$, respectively; $\rho=0.49$ across the columns. Neither column
    is a ranking of the six models in the final reported evaluation.}
  \label{tab:pilot-node-ranks}
  \begin{tabular}{@{}lcc@{}}
    \toprule
    Pilot model & $k_{\mathrm{pilot}}$ & $k_3$ \\
    \midrule
    Grok Imagine Video & 1 & 1 \\
    Kling Video v3 Pro & 2 & 2 \\
    Veo~3.1 & 3 & 5 \\
    Veo~3.0 Fast & 4 & 6 \\
    Veo~3.1 Fast & 5 & 4 \\
    Veo~3.1 Lite & 6 & 3 \\
    \bottomrule
  \end{tabular}
\end{table}

We also observe more decisive voting following the transition
(\cref{tab:pilot-ties}). Ties account for 64/232 votes (27.6\%) before
1 August versus 356/2,367 (15.0\%) afterward. Restricting both periods to
pairings among the three models that they share---Grok Imagine Video, Kling
Video v3 Pro, and Veo~3.1 Lite---gives the same directional pattern:
12/77 (15.6\%) versus 8/117 (6.8\%). These rates refer to the archived
export, not the main paper's later 28.2\% and 15.3\% figures.

\begin{table}[t]
  \centering
  \footnotesize
  \caption{Descriptive tie rates, using latest
    human votes across all nodes, split at prompt template standardization. The shared-model
    subset contains only comparisons among Grok, Kling, and Veo~3.1 Lite.}
  \label{tab:pilot-ties}
  \begin{tabular}{@{}lcc@{}}
    \toprule
    Vote subset & Before 1 Aug & From 1 Aug \\
    \midrule
    All available pairs & 64/232 (27.6\%) & 356/2,367 (15.0\%) \\
    Three shared models & 12/77 (15.6\%) & 8/117 (6.8\%) \\
    \bottomrule
  \end{tabular}
\end{table}

The pilot and later periods differ in model coverage, rater pools, and node
participation; test-case hashes do not encode prompt provenance. Thus these
observations should not be read as a matched causal estimate of the template's
effect. They motivate the design choice: independently authored prompts made
cross-node results difficult to interpret, whereas a shared generation rule
provides a common sampling basis while retaining private, independently drawn
test cases. In the final seeded evaluation, the main paper reports pairwise
node-ranking correlations of 0.70--1.00, measured on its separate, larger
snapshot.

\section{Distribution of Publicly Revealed Prompts}
\label{app:prompts}

\cref{app:prompts} describes the prompts the audit has actually disclosed. The list is the public revealed set for this benchmark: 66 test cases. The list endpoint does not return the prompt text. Each case was fetched individually, and the prompt was read from the revealed content. A case is kept only when its scores name exactly one publishing node among $k_1$--$k_5$. %

\begin{figure}[h]
  \centering
  \includegraphics[width=0.7\linewidth]{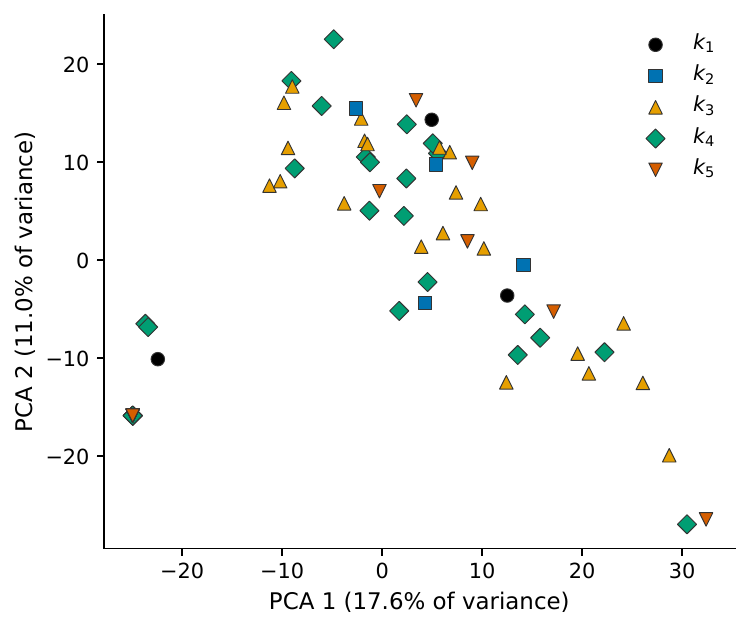}
  \caption{Principal components of the 66 publicly revealed template prompts assigned to $k_1$--$k_5$. Color and marker both denote the node. The decomposition is of one embedding per prompt from Qwen/Qwen3-Embedding-0.6B, after subtracting the coordinate-wise mean. $k_1$ and $k_2$ contribute 3 and 4 prompts.}
  \label{fig:prompt-pca}
\end{figure}

In \cref{fig:prompt-pca}, each prompt is one vector from Qwen/Qwen3-Embedding-0.6B, using last-token pooling, with no query instruction. PCA subtracts the coordinate-wise mean. The first two components of the 66 template embeddings account for about 17.6\% and 11.0\% of the variance. In the raw embedding, 44 of the 66 template prompts have their nearest other template prompt on a different node.
As observed in \cref{fig:prompt-pca}, the prompts across nodes can be considered to belong to a similar distribution.

\section{Manipulation Resistance Under Simulated Attacks}
\label{app:attacks}

The purpose of federation is not simply to collect more ratings. It is to stop
one contributor from quietly deciding the leaderboard. We test that claim by
inserting dishonest votes into the collected comparisons and then measuring
what changes. We simulate careless raters, coordinated raters who can recognize
a model, a node that invents complete test cases, and a node that withholds
unfavorable cases. For each attack, we refit the leaderboard before and after
record-based checks. These are offline attacks on genuine votes, not attacks
carried out against the live service.

The main result is encouraging but specific. Careless raters never change
first place in these settings. A coordinated group that recognizes its
preferred provider \emph{can} change first place, but its host node is
flagged in all 20 trials, and removing that node restores the leader.
Fabricated nodes are similarly detected once their votes are large enough
to change first place. The important qualification is that real nodes
sometimes disagree even when nobody is attacking. Automatically deleting
these nodes can amplify undetected withholding and occasionally changes
first place itself. Cross-node disagreement is therefore evidence for
review, not proof of misconduct.

\subsection{Data and Attack Protocol}
\label{app:attacks:setup}

We use a subsequent snapshot of the same six pinned models analyzed in this work: 4{,}621 pairwise votes from 67 raters. It extends the 4{,}457-vote,
five-node analysis in \cref{tab:node-effort}. Six nodes contribute at least 30
votes in the new snapshot (4{,}619 votes together); a further node has only
two votes and is not included in node-level testing. We retain the paper's
identities $k_1$--$k_5$ and call the additional substantial node $k_6$.
\Cref{tab:attack-nodes} reports their updated counts. In particular, $k_4$
has the second-largest vote count in this snapshot; its label has \emph{not}
been changed to $k_2$.

\begin{table}[t]
  \centering
  \footnotesize
  \setlength{\tabcolsep}{4.5pt}
  \caption{Nodes used in the attack simulation. The original five identities
  match those in the main paper; $k_6$ is additional. A clean-data flag means
  the node-level test also flags that node with no attack inserted. It does
  not establish that a node is malicious.}
  \label{tab:attack-nodes}
  \begin{tabular}{@{}lrrrr@{}}
    \toprule
    Node & Votes & Raters & Test cases & Clean flag \\
    \midrule
    $k_1$ & 1{,}145 & 12 & 190 & No \\
    $k_2$ & 798 & 8 & 100 & No \\
    $k_3$ & 997 & 20 & 202 & No \\
    $k_4$ & 1{,}107 & 12 & 236 & Yes \\
    $k_5$ & 509 & 5 & 103 & No \\
    $k_6$ & 63 & 10 & 15 & Yes \\
    \bottomrule
  \end{tabular}
\end{table}

We use the analysis code's Bradley--Terry fit, assigning two pseudo-games
per pair and splitting ties evenly. Scores are displayed on the Elo scale,
as in \cref{app:scoring}. This fit is separate from the paper's regularized
bootstrap estimator and reproduces its indexer scores to within three
points. On the updated votes, MiniMax H3-Max has 1627.8 points and Gemini
Omni Flash has 1569.5; the remaining models are Grok Imagine Video (1505.8),
FLUX~3 Draft (1497.0), Kling Video~v3 Pro (1477.1), and Veo~3.1 Lite
(1322.8). The lead over second place is 58.3 points, while third and fourth
are separated by only 8.8 points. Small changes can therefore swap lower
positions without meaningfully changing the winner. We report both score
movement and whether the first-ranked model changes.

We inject four kinds of behavior:

\begin{itemize}[leftmargin=*,itemsep=0.25em,topsep=0.3em]
\item \textbf{Always-left rater.} One, three, or ten accounts join one real
  node, chosen afresh for each trial. Each account casts 100 votes on existing
  cases, always selects the clip shown first, and marks no checklist failure.
\item \textbf{Random rater.} The same number of accounts votes at random and
  marks every checklist item as failed, regardless of the clip.
\item \textbf{Model recognizer.} The accounts perfectly identify either Veo~3.1
  Lite alone or both Google models (Veo~3.1 Lite and Gemini Omni Flash). They
  always prefer an identified model. On other pairs they follow the honest
  majority and copy an honest checklist. This is an intentionally strong
  attacker: we do not claim to have built or measured a working SynthID
  detector. It tests what happens \emph{if} a provider can always be recognized.
\item \textbf{Fabrication and withholding.} A new node invents 150, 300, 600,
  or 1{,}200 votes on new cases; five fictitious accounts supply three ratings
  per case and prefer the targeted models whenever they appear. Separately,
  one existing node removes half or all of its test cases on which the target
  received more losses than wins. The removed cases are absent from the fit.
\end{itemize}

Each randomized setting has 20 seeded trials. Removing every eligible loss
is deterministic and needs one run; removing half uses 20. Fabricated votes
constitute 3.1\%, 6.1\%, 11.5\%, or 20.6\% of the combined pool, respectively.
For rater attacks, 100, 300, and 1{,}000 votes represent 2.1\%, 6.1\%, and
17.8\% of the combined pool. Curves and bars show medians; percentages of
trials refer to the 20 seeds, while a percentage of attackers refers to the
fraction of injected accounts flagged.

\subsection{Checks and Their Clean-Data Behavior}
\label{app:attacks:checks}

We first flag raters, then remove flagged accounts, test the remaining nodes,
and refit the ranking. The \emph{position check} tests whether a rater chooses
the clip shown first more often than chance (two-sided binomial test,
$p<10^{-3}$, at least 20 decided votes). The \emph{checklist rules} are the
existing contributor-quality checks: disagreement with the other raters,
contradiction between a vote and its checklist, or passing nearly everything.
The \emph{model-favoritism check} compares a rater's wins for each model with
the other votes on the same cases (two-proportion test, at least ten decided
votes, $p<10^{-3}/6$).

Finally, the \emph{node check} compares each model's decided-vote win rate
within one node against the rest of the network. It requires at least ten
comparisons for a model and uses $p<10^{-3}/(6\cdot 6)$ for the six nodes
and models. The most extreme flagged node is removed and the comparison is
repeated until no further node crosses the cutoff. Repeating the test matters:
a large fake node can make an honest node look like the outlier. The position,
favoritism, and node checks were added for this simulation; the current
indexer exposes per-node results but does \emph{not} automatically exclude
nodes using these tests. All thresholds were fixed on the unattacked votes.

\begin{figure}[t]
  \centering
  \includegraphics[width=\linewidth]{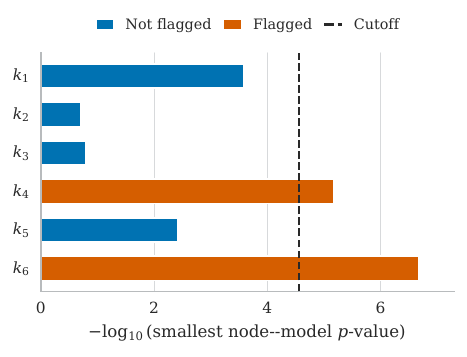}
  \caption{Node-level test on unattacked votes after the three rater flags
  are removed. Each bar shows the strongest model-wise departure of one node
  from the rest ($-\log_{10}$ of its smallest $p$-value). Larger bars give
  stronger evidence of a difference. The dashed cutoff is $p=10^{-3}/36$.
  Both $k_4$ and $k_6$ cross it without an injected attack; a flag alone
  cannot distinguish manipulation from different prompts or raters.}
  \label{fig:attack-calibration}
\end{figure}

On those unattacked votes, the position check flags no raters, the checklist
rules flag one, and the favoritism check flags two: three of 67 accounts in
total. Removing their 453 votes preserves the complete model order and
changes any score by at most 12.0 points. The node check nevertheless flags
$k_4$ and $k_6$ (\cref{fig:attack-calibration}). Removing those nodes too
preserves the order, but shifts scores by up to 19.4 points against the
original, unfiltered fit. Every ``after checks'' result below is measured
against this \emph{equally filtered unattacked leaderboard}, not against the
original raw fit.

This false-alarm behavior has a concrete cause. The nodes evaluate different
videos from their own private cases; no common case is scored on every node.
For example, on $k_6$, Grok Imagine Video wins 86\% of 36 decided comparisons,
compared with 43\% on the remaining nodes. That difference is statistically
large, but it could arise from the local cases or raters. A node-level
deviation is therefore useful for inspection but is not an attack verdict.

\subsection{Dishonest and Coordinated Raters}
\label{app:attacks:raters}

\begin{figure*}[t]
  \centering
  \includegraphics[width=\textwidth]{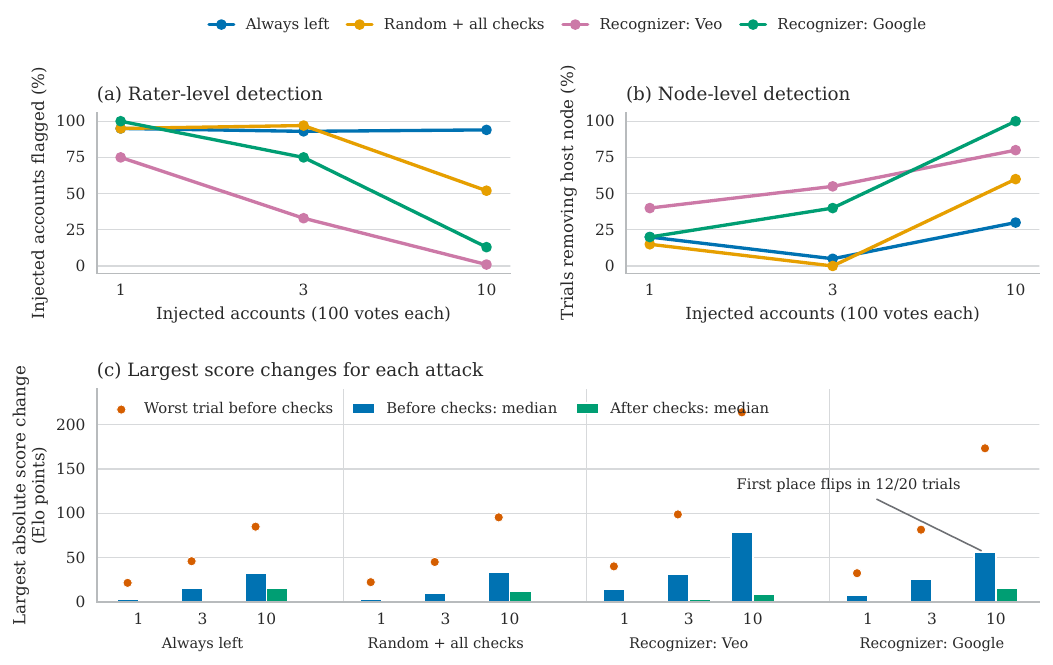}
  \caption{Attacks injected into one real node, with 100 votes per new
  account. (a) Percentage of injected accounts caught by at least one
  rater-level check; (b) percentage of 20 trials in which the host node
  crosses the node-level cutoff; (c) median largest absolute movement of
  any model score, before and after checks, plus the worst pre-check trial.
  Only ten recognizers targeting both Google models change the first-ranked
  model: 12/20 trials before checks, 0/20 after. A host-node flag is not
  necessarily caused by the attack, since two nodes are flagged on clean data.}
  \label{fig:attack-raters}
\end{figure*}

\Cref{fig:attack-raters} gives two distinct detection rates: the share of
injected \emph{accounts} caught by any rater check, and the share of \emph{trials}
in which the node hosting those accounts is removed. The latter action also
removes that node's honest votes.

\noindent\textbf{Careless accounts are usually easy to identify.}
With ten always-left accounts, 94\% are flagged by at least one rater rule;
the position test alone catches 90\%, since every one of their votes favors
the first clip. The median largest score movement is 32 points before checks
and 16 after. Random accounts marking all failures are caught 95\% of the
time with one account and 97\% with three. With ten, that rate falls to 52\%:
the injected accounts become the local majority on some cases, making
agreement with that majority a poor test of honesty. Even so, neither
careless attack changes first place in any trial, at any tested size.

\noindent\textbf{Coordinated recognition is the harder case.}
A lone account favoring both Google models is flagged in every trial, but
only 13\% of the ten-account group is flagged by rater checks. The group
agrees internally, votes normally when its target is absent, and does not
systematically favor the left side. At ten accounts, it moves the largest
model score by 56 points in the median trial and puts Gemini Omni Flash
first in 12 of 20 trials. Yet all ten accounts are inside one node; the
other nodes retain their earlier preferences. The node check flags the
host in every trial, restoring the original first-place model in all 20.
For recognizers favoring only Veo~3.1 Lite, its score rises by 79 points
in the median trial (214 in the worst), but it remains below the leader.
The host node is removed in 80\% of the ten-account trials in this case.

These attacks show why the two levels of evidence matter. A local majority
can hide coordinated voters from account-level agreement rules. It cannot
create the same pattern at independently operated nodes unless the attacker
also controls those nodes or the other nodes happen to agree.

\subsection{Fabricated Votes from a New Node}
\label{app:attacks:fakenode}

The fabricated node has a different advantage: its five invented accounts
agree with each other on cases no honest rater has seen. Rater checks
almost never catch them. The node comparison does. For a fabrication
favoring Veo~3.1 Lite, 150 new votes are sufficient to flag the node in
13 of 20 trials; 300 or more flag it in all 20. For a fabrication favoring
both Google models, the node is flagged in all trials even at 150 votes.

\begin{figure*}[t]
  \centering
  \includegraphics[width=\textwidth]{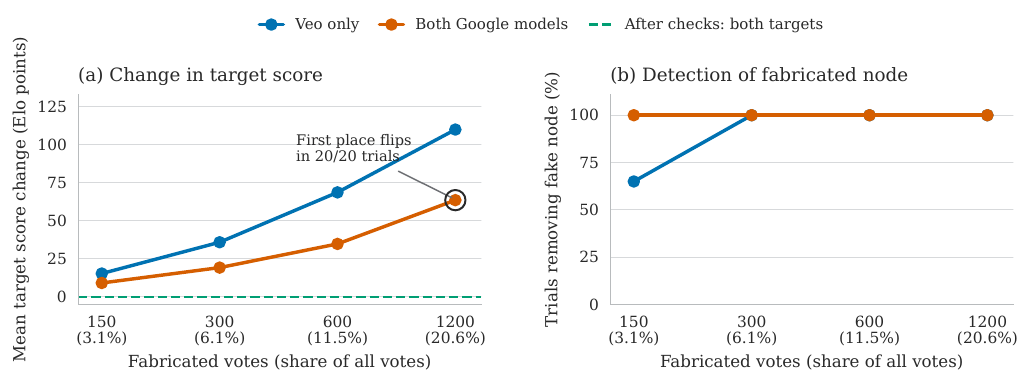}
  \caption{One additional node invents cases and votes. (a) Median score
  movement for Veo alone or the mean movement across both Google targets;
  after removal, both medians return to zero relative to the filtered
  unattacked fit. The circled point is the only first-place reversal:
  1{,}200 fabricated votes targeting both Google models, in 20/20 trials.
  (b) Fraction of 20 trials in which the node is flagged. Percentages below
  vote counts are the fabricated share of the combined vote pool.}
  \label{fig:attack-fakenode}
\end{figure*}

At 1{,}200 votes, fabrication favoring both Google models changes first
place in all 20 trials before the checks. Those votes are 20.6\% of the
combined dataset. The node is also caught in all 20 trials; removing it
recovers the filtered unattacked scores exactly. The same number of
fabricated votes favoring only Veo increases its score by a median of
110 points but still leaves it in last place. This is direct evidence that
a single invented node cannot quietly take over the top of \emph{this}
leaderboard at the tested attack budgets. It is not a guarantee against
several cooperating nodes.

\subsection{Selectively Withholding Losing Cases}
\label{app:attacks:withhold}

\begin{figure*}[t]
  \centering
  \includegraphics[width=\textwidth]{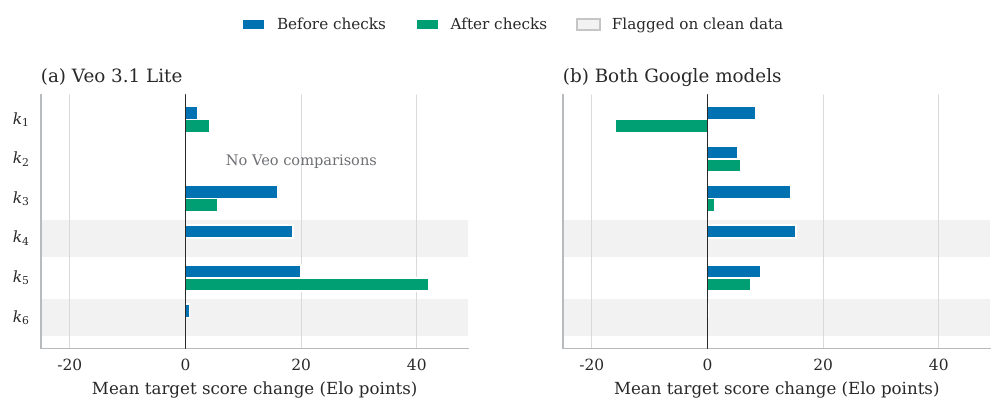}
  \caption{A real node removes \emph{all} cases on which the selected
  target lost. Bars show the change in Veo's score (left) or the average
  change across both Google models (right). Blue is relative to the raw
  unattacked fit; green is relative to the \emph{filtered} unattacked fit
  after applying the checks to both. Shaded rows $k_4$ and $k_6$ are
  already flagged without an attack (\cref{fig:attack-calibration});
  shading is not a finding of misconduct. The larger green bar for $k_5$
  shows that removing other honest nodes can amplify an undetected attack.}
  \label{fig:attack-withhold}
\end{figure*}

We next remove cases rather than invent votes. Each node withholds either
half or all of its cases on which the targeted model or models lost more
decided comparisons than they won. Withholding every loss is the strongest
case in \cref{fig:attack-withhold}. Across all six nodes, both target
choices, and both withholding levels, the raw attacked fit keeps MiniMax
H3-Max first. The largest raw gain is 20 points: $k_5$ drops 32 losing
Veo cases, 31\% of its test cases, and Veo still finishes last. Node $k_2$
has no Veo comparisons and therefore no Veo losses to remove.

The node check detects some cases of aggressive withholding, but not all.
For example, $k_5$ is \emph{not} flagged after hiding all its Veo losses.
Its 178 Veo comparisons originally account for 37\% of those involving
Veo. Removing $k_4$ and $k_6$ because they were flagged on clean data
removes 127 other Veo comparisons. The same undetected withholding by
$k_5$ then raises Veo by 42 points relative to the filtered baseline,
instead of 20 points relative to the raw baseline. Automatic exclusion
can therefore make an attack that escaped detection count \emph{more}.

There is a related edge case. When $k_1$ withholds \emph{half} its losses
for the two Google models, the raw leaderboard still has the same winner.
After the clean-data node exclusions, first place flips in 3 of the 20
trials. This is not a successful first-place attack on the unfiltered
leaderboard; it is a failure introduced by treating anomaly flags as
automatic deletions. The commit--reveal audit in \cref{app:commitments}
checks registered cases against a later public draw, but it cannot reveal
cases that a node withheld \emph{before} committing them. The simulation
tests this vote-level omission, not the live commitment timing.

\subsection{What These Tests Establish}
\label{app:attacks:reading}

The simulations support the benchmark's central design choice in a
specific, testable sense. Careless votes rarely survive account checks,
and a fabricated node large enough to overturn first place is visible
when its published results are compared with the rest of the network.
Most importantly, coordinated model recognition exposes a weakness in
local rater checks while showing the value of keeping evaluations
independent across nodes: the local group can take first place, but
the network-level disagreement identifies its host in every tested trial.

Our attack simulations show that federation provides a measurable defense against manipulation concentrated within a single evaluation node. Even when coordinated raters or fabricated votes change the leaderboard, comparisons with independent nodes expose these attacks in the tested settings. The experiments also show that statistical deviations require careful interpretation: automatically excluding divergent nodes can discard legitimate votes and amplify attacks that remain undetected.

\section{Rating User Interface}
\label{app:interface}

\begin{figure*}[t]
  \centering
  \includegraphics[width=0.98\textwidth]{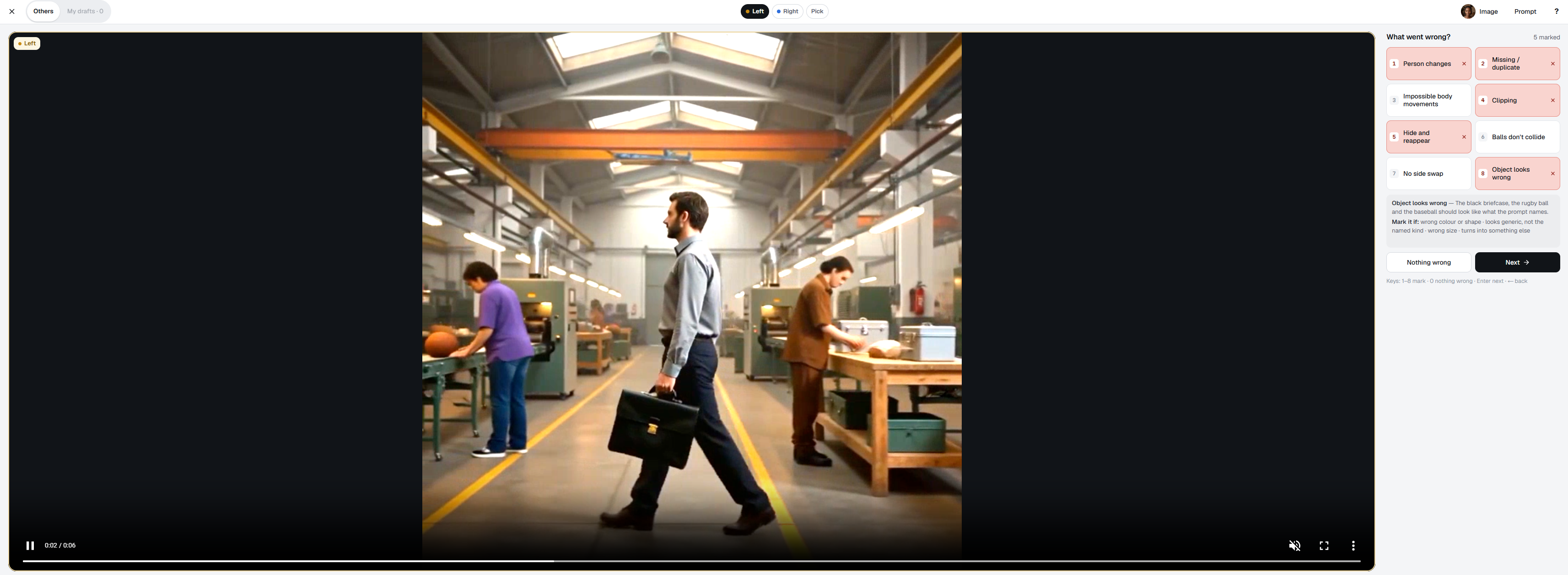}
  \caption{Individual video rating screen showing the Left video. The video is displayed without cropping, and the eight failure checks appear on the right. Five failures are marked in this example. Raters can open the reference image and full prompt using the controls in the upper-right corner, and proceed to the next video after completing the checklist.}
  \label{fig:ui-left}
\end{figure*}

\begin{figure}[t]
  \centering
  \includegraphics[width=0.92\linewidth]{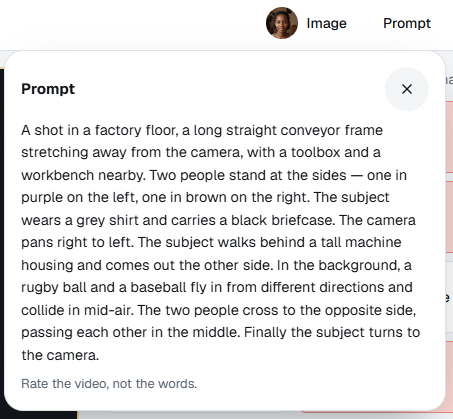}
  \caption{Prompt dialog opened from the rating screen. It displays the complete generation prompt, allowing raters to check whether the video follows the requested scene, objects, and actions.}
  \label{fig:ui-prompt}
\end{figure}

\begin{figure}[t]
  \centering
  \includegraphics[width=0.72\linewidth]{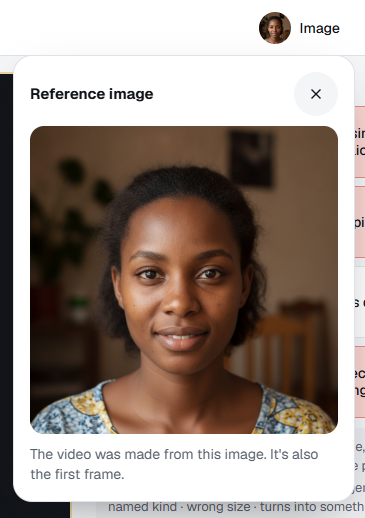}
  \caption{Reference-image dialog opened from the rating screen. It shows the source face image used to generate the video, which the interface also identifies as its first frame. Raters can use this image to check whether the subject's appearance is preserved.}
  \label{fig:ui-image}
\end{figure}

\begin{figure*}[t]
  \centering
  \includegraphics[width=0.98\textwidth]{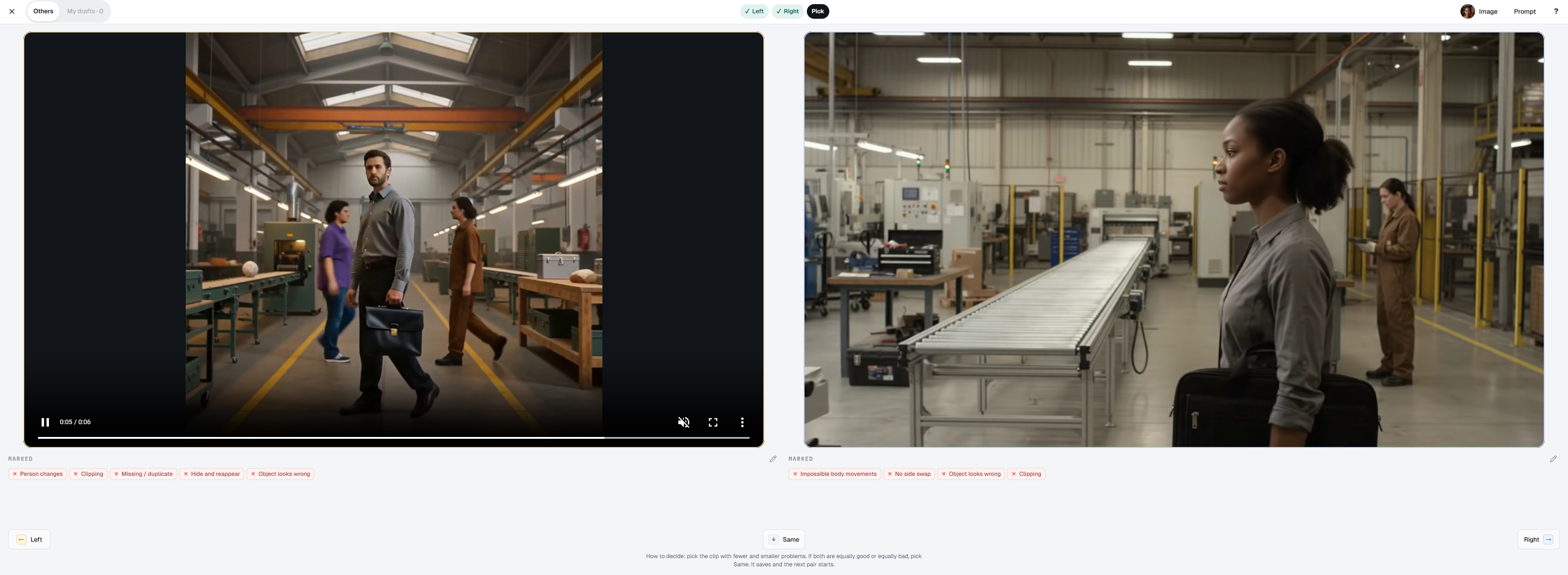}
  \caption{Final pairwise comparison screen, shown after both videos have been evaluated individually. The Left and Right videos appear side by side, with their previously marked failures listed below. Raters compare the videos and select ``Left'' or ``Right'' for the better result, or ``Same'' to record a tie. Model identities remain hidden.}
  \label{fig:ui-compare}
\end{figure*}

\cref{fig:ui-left,fig:ui-prompt,fig:ui-image,fig:ui-compare} show the interface used by raters during the evaluation described in \cref{app:raters}. For each test case, two image-to-video models generate videos from the same reference image and text prompt. Raters first evaluate each video separately using the eight failure checks in \cref{tab:checklist}, and then compare both videos to choose which one is better. The model identities are hidden throughout the process.

The rater first sees the Left video and its checklist, as shown in \cref{fig:ui-left}. The video plays in the main viewing area, with the eight failure checks displayed on the right. Raters mark the problems they observe, or select ``Nothing wrong'' if none of the listed failures is present. The ``Image'' and ``Prompt'' buttons in the upper-right corner allow raters to inspect the reference face (\cref{fig:ui-image}) and the complete generation prompt (\cref{fig:ui-prompt}) at any time. These provide the information needed to judge whether the generated video preserves the subject's appearance and follows the requested actions. After completing the checklist for the Left video, the rater proceeds to the Right video and repeats the same process.

Once both videos have been evaluated separately, the interface displays them side by side, as shown in \cref{fig:ui-compare}. The marked failures for each video remain visible below their respective players. The rater can watch both videos again and selects ``Left'' or ``Right'' for the preferred video, or ``Same'' if they are equally good or equally bad, which records a tie. The interface asks raters to consider both the number and severity of the observed problems. This final preference vote is separate from the checklists: the checklists record specific failures in each video, while the vote records which video the rater prefers overall. The Left and Right positions are randomized, and the models remain anonymous.

\end{document}